\documentclass[10pt,twocolumn,letterpaper]{article}

\usepackage{cvpr}              % To produce the CAMERA-READY version
\usepackage{times}
\usepackage{epsfig}
\usepackage{graphicx}
\usepackage{amsmath}
\usepackage{amssymb}

\definecolor{cvprblue}{rgb}{0.21,0.49,0.74}
\usepackage[pagebackref,breaklinks,colorlinks,allcolors=cvprblue]{hyperref}

\def\paperID{17} % *** Enter the Paper ID here
\def\confName{CVPR}
\def\confYear{2025}

\definecolor{grayhighlight}{RGB}{213,229,255}

\newsavebox\CBox

\begin{document}
	
	%%%%%%%%% TITLE
	\title{Bokeh Effect Rendering with Deep Learning on Smartphone GPUs: \\ Mobile AI 2026 Challenge Report}
	
	\author{
		% organizers: please fix the authors/ the order!
		Andrey Ignatov \and Georgy Perevozchikov \and Radu Timofte 
		% ZX Vip
		\and Biao Wu \and Yaowei Guo \and Si Gao \and Shaoli Liu \and Chengjian Zheng \and Diankai Zhang \and Ning Wang
		% Motong AI Studio
		\and Kang Chen \and Shijun Yan \and Aiwen Jiang \and Zhifeng Wang \and Qiuhai Yan \and Sunzhe Yang
	}
	
	\maketitle

	%%%%%%%%% ABSTRACT
	\begin{abstract}
		 Due to the limitations of compact optical systems in mobile cameras, the generation of pronounced Bokeh effects is inherently constrained on mobile devices, thus various computational photography based approaches are used to mimic this effect. This creates a need for efficient deep learning models that are not only performant but can also be deployed on constrained mobile hardware. In this Mobile AI challenge, we address this problem and propose the participants to design fast solutions that can produce shallow depth-of-field photos while running on popular smartphone GPUs from Qualcomm and Arm. For this, the participants were provided with a large-scale EBB! bokeh dataset consisting of 5K shallow / wide depth-of-field image pairs captured using the Canon 7D DSLR camera. The runtime of all models was evaluated on the Snapdragon 8 Elite Gen 5 and Dimensity 9500 chipsets with the Adreno and Mali GPUs, respectively. Top solution proposed in this challenge is able to add pronounced bokeh effect for 1024$\times$1024 px images on both platforms under 50 milliseconds. A comprehensive description of the models developed in the challenge is provided in this paper.
		
	\end{abstract}
	{\let\thefootnote\relax\footnotetext{%
			\hspace{-5mm}$^*$Andrey Ignatov, Georgy Perevozchikov and Radu Timofte are the organizers of the Mobile AI 2026 challenge \textit{(andrey@vision.ee.ethz.ch, georgii.perevozchikov@uni-wuerzburg.de, radu.timofte@uni-wuerzburg. de)}. The other authors participated in the challenge. \\ Appendix \ref{sec:apd:team} contains the authors' team names and affiliations.\\ \\ Mobile AI 2026 Workshop website: \\ \url{https://ai-benchmark.com/workshops/mai/2026/}
	}}
	
	%%%%%%%%% BODY TEXT
	\section{Introduction}
	
\begin{figure*}[t!]
	\centering
	\setlength{\tabcolsep}{1pt}
	\resizebox{\linewidth}{!}
	{
		\begin{tabular}{cccccc}
			Wide Depth-of-field & Shallow Depth-of-field & Wide Depth-of-field & Shallow Depth-of-field & Wide Depth-of-field & Shallow Depth-of-field\\
			\includegraphics[width=0.34\linewidth]{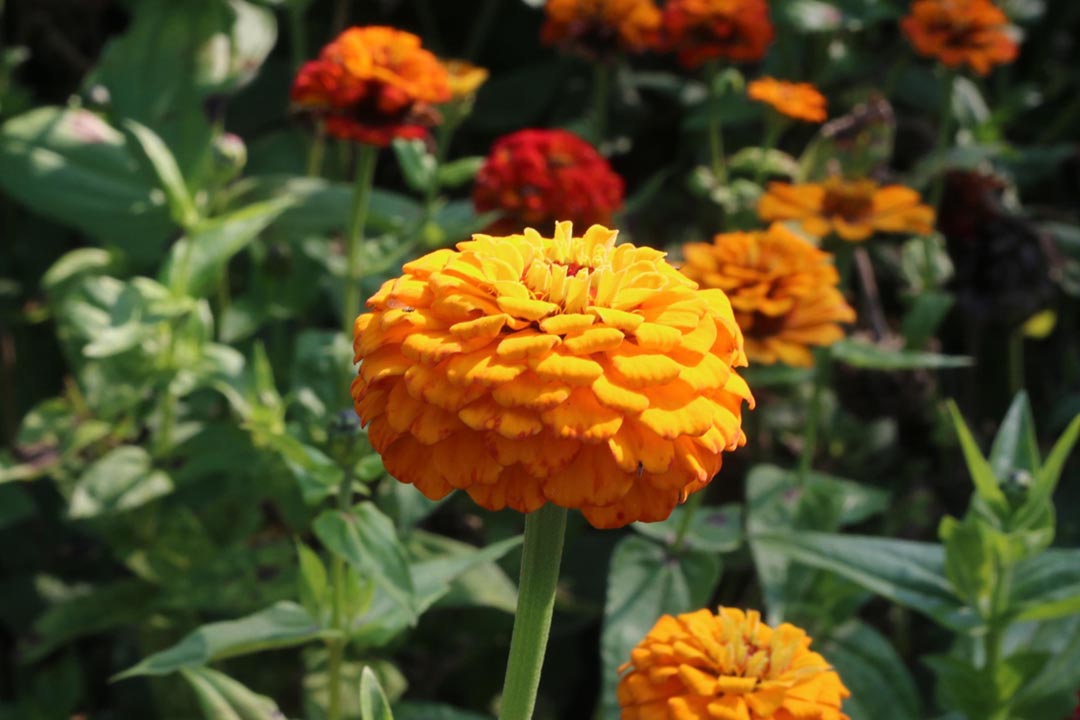}&
			\includegraphics[width=0.34\linewidth]{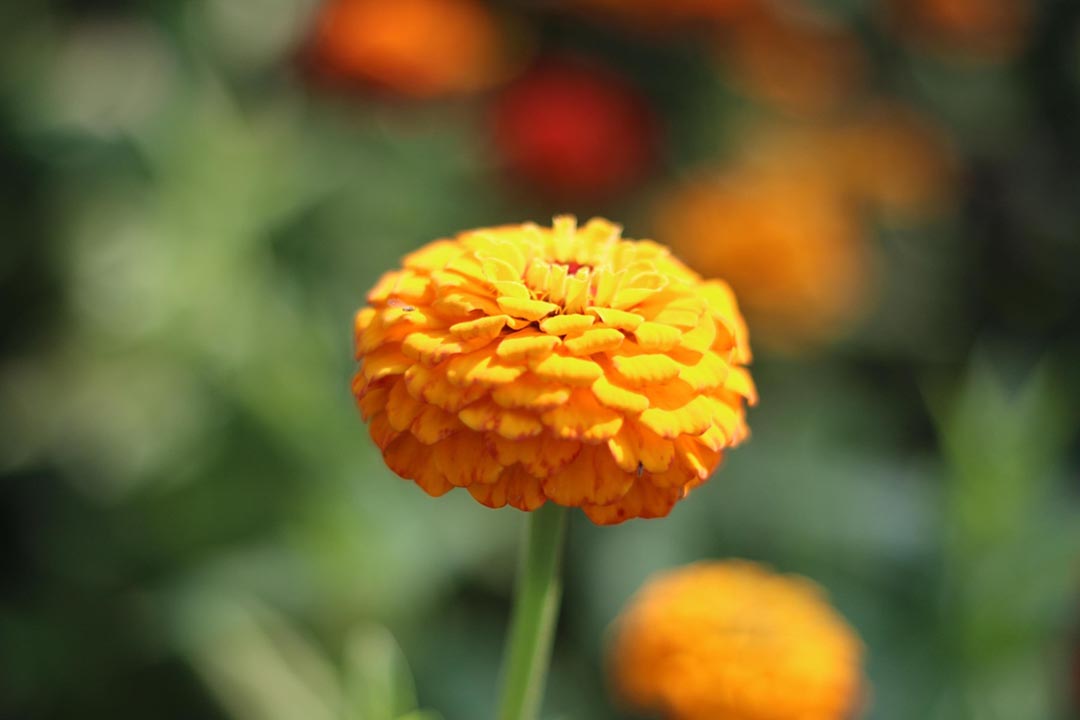}& \hspace{0.8mm}
			\includegraphics[width=0.34\linewidth]{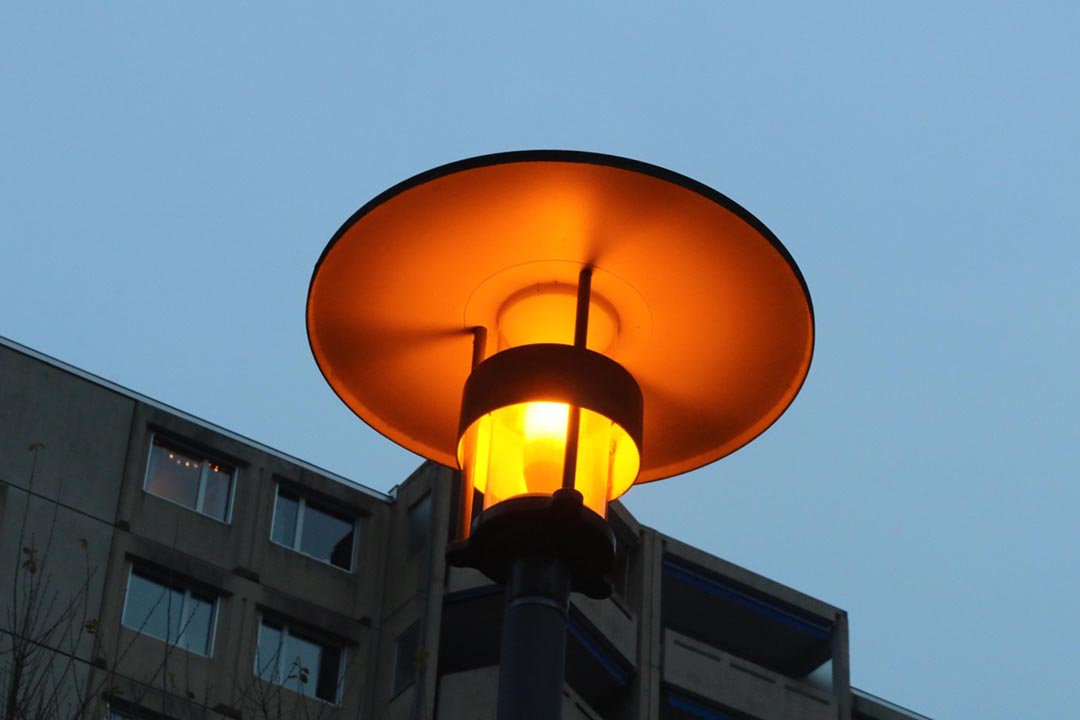}&
			\includegraphics[width=0.34\linewidth]{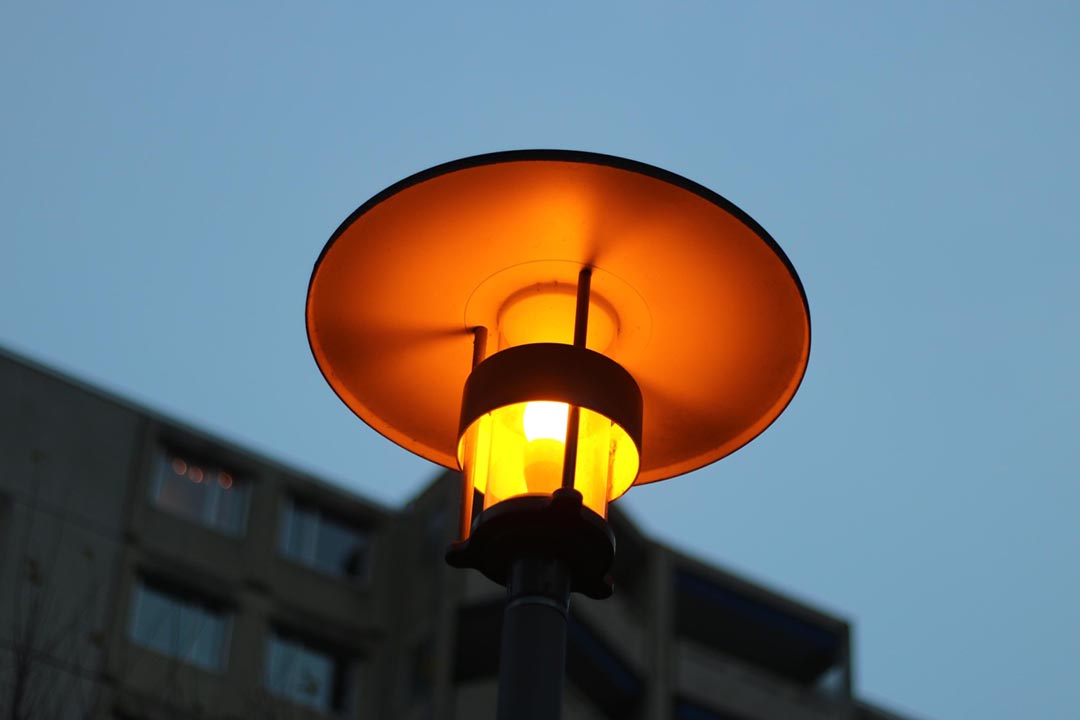}& \hspace{0.8mm}
			\includegraphics[width=0.34\linewidth]{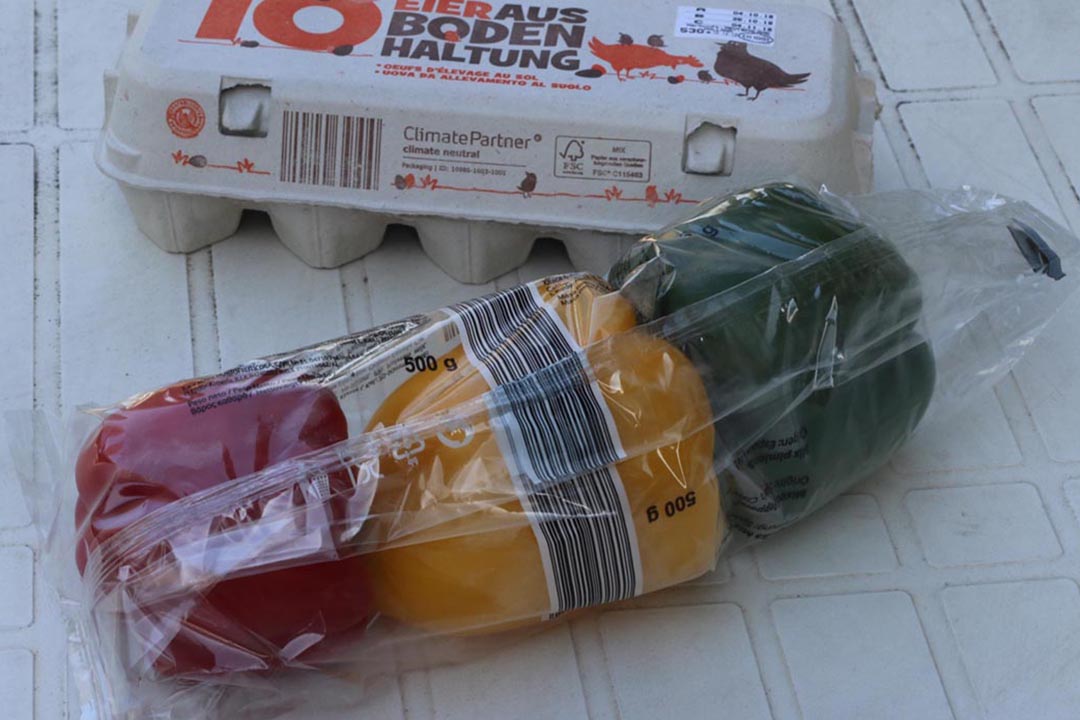}&
			\includegraphics[width=0.34\linewidth]{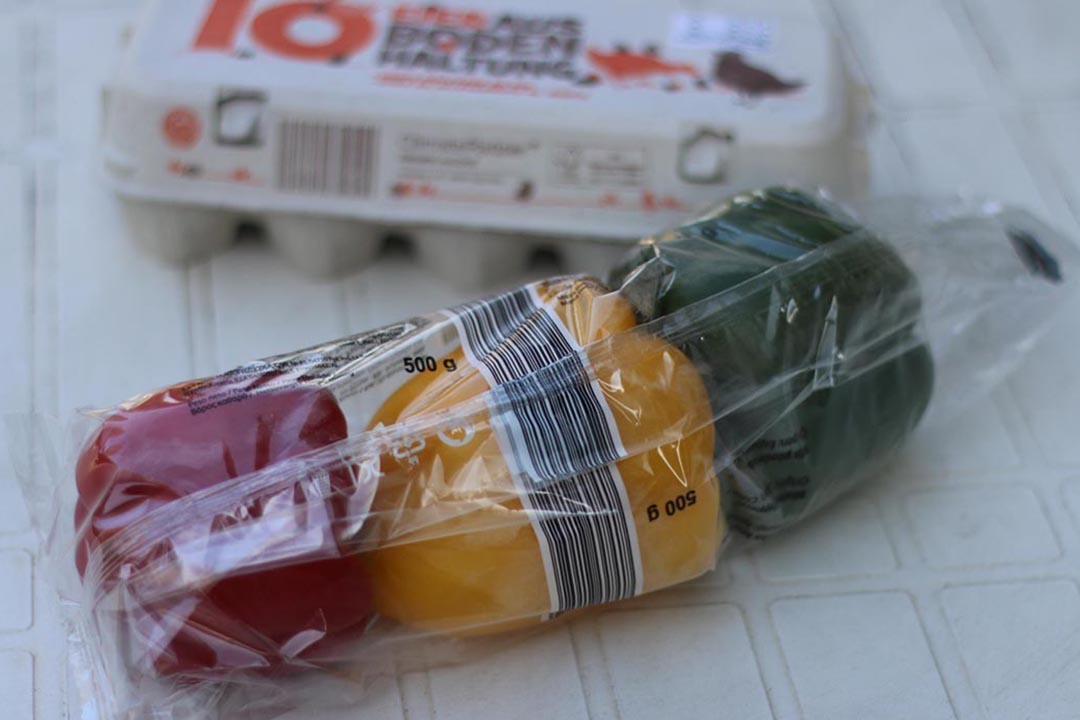} \\
			\includegraphics[width=0.34\linewidth]{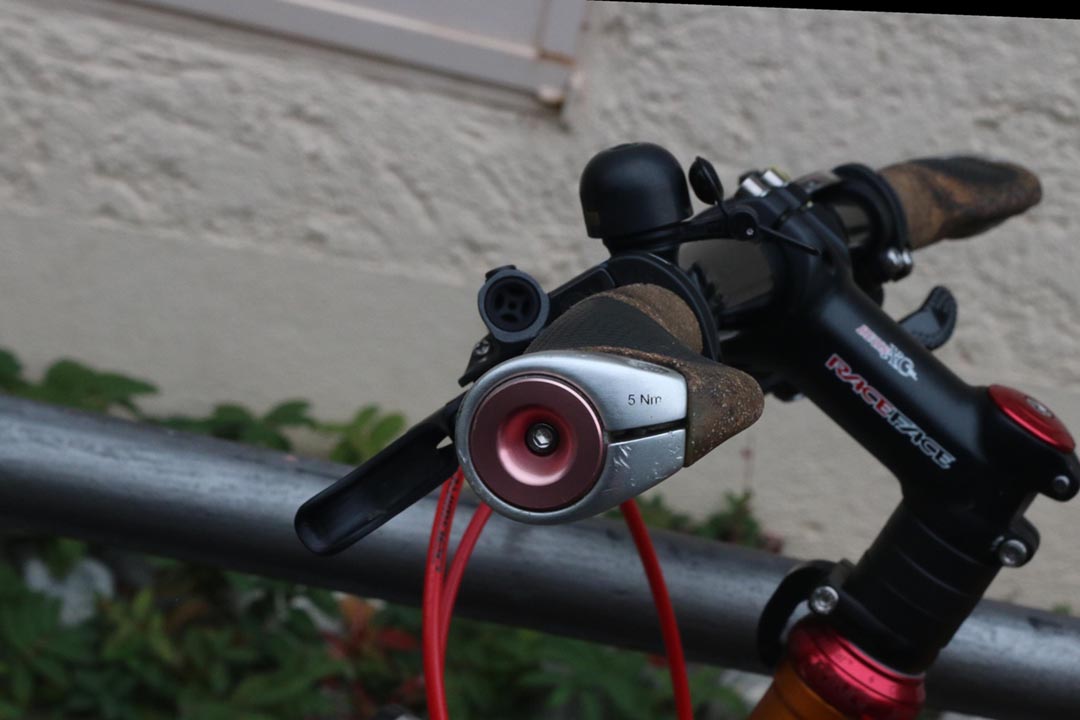}&
			\includegraphics[width=0.34\linewidth]{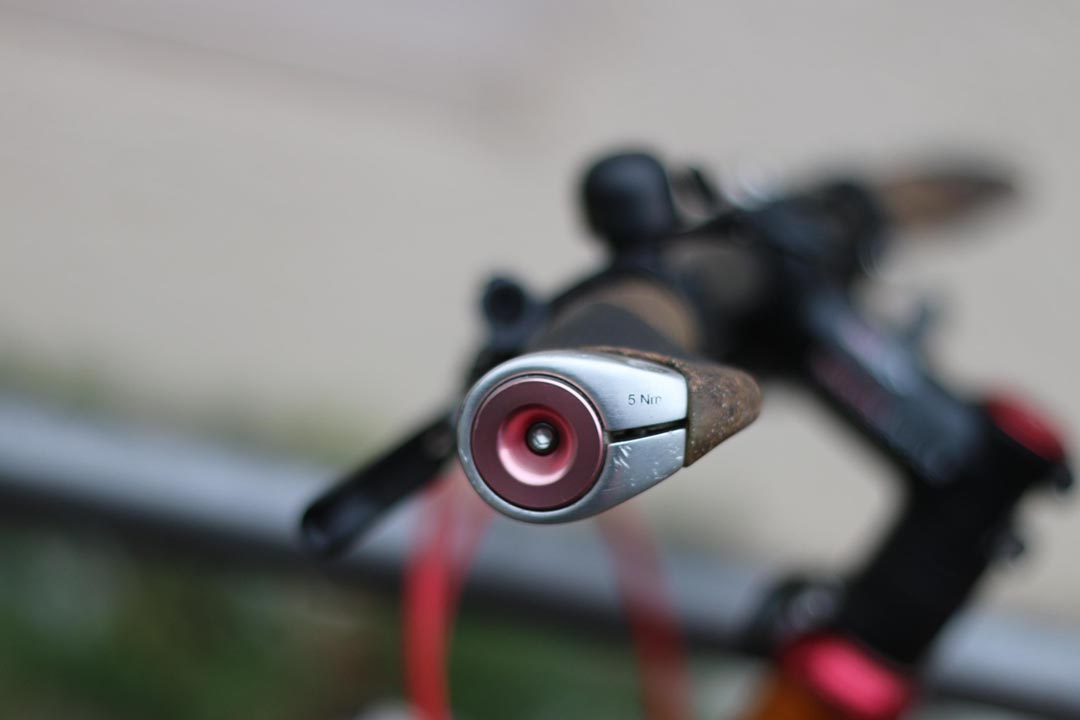}& \hspace{0.8mm}
			\includegraphics[width=0.34\linewidth]{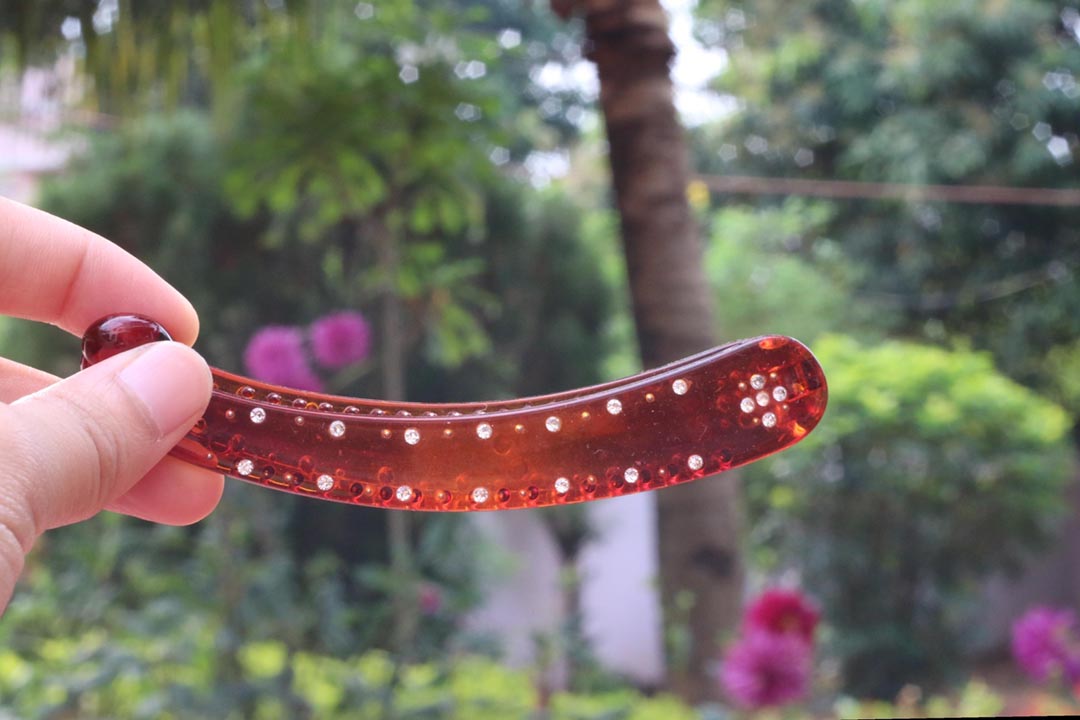}&
			\includegraphics[width=0.34\linewidth]{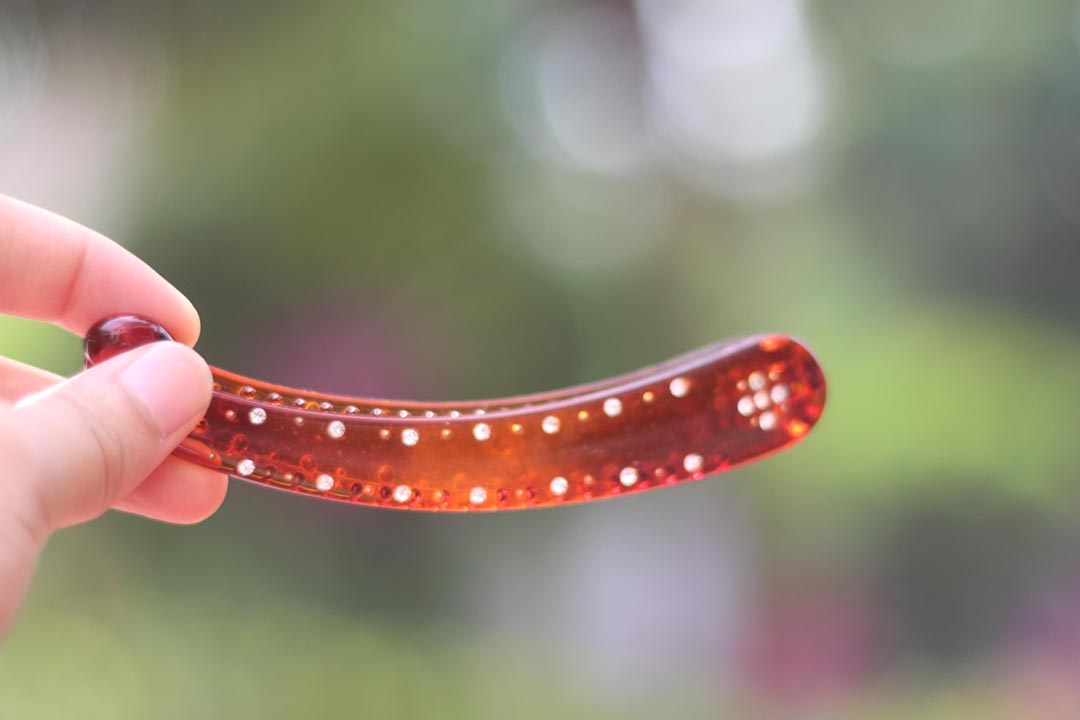}& \hspace{0.8mm}
			\includegraphics[width=0.34\linewidth]{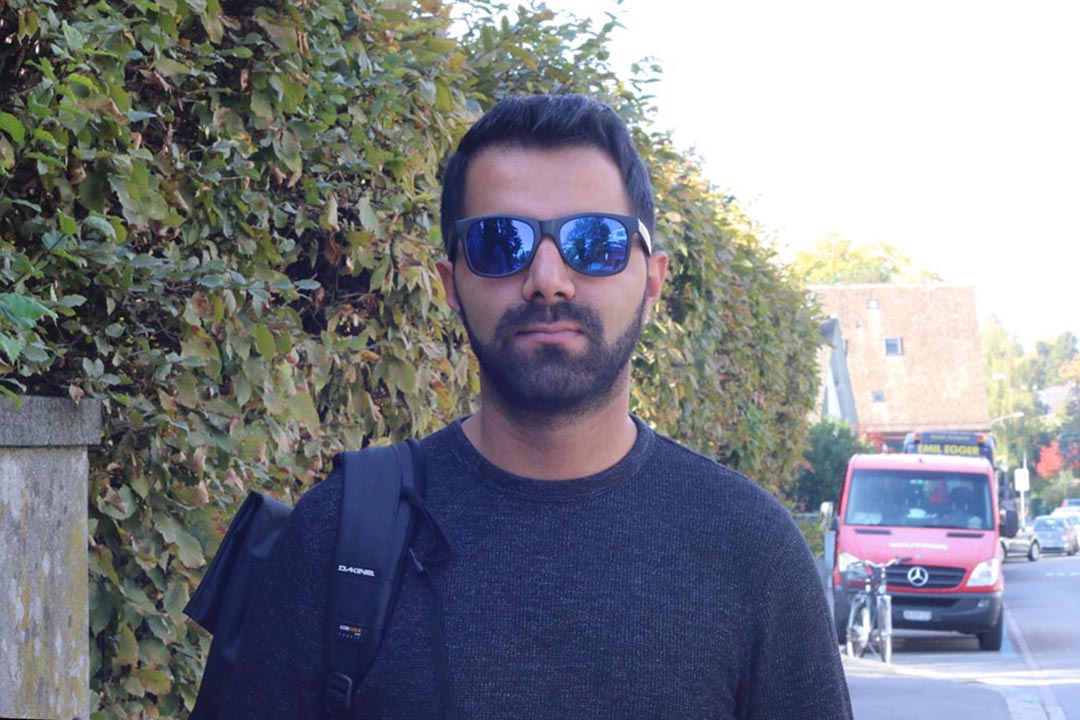}&
			\includegraphics[width=0.34\linewidth]{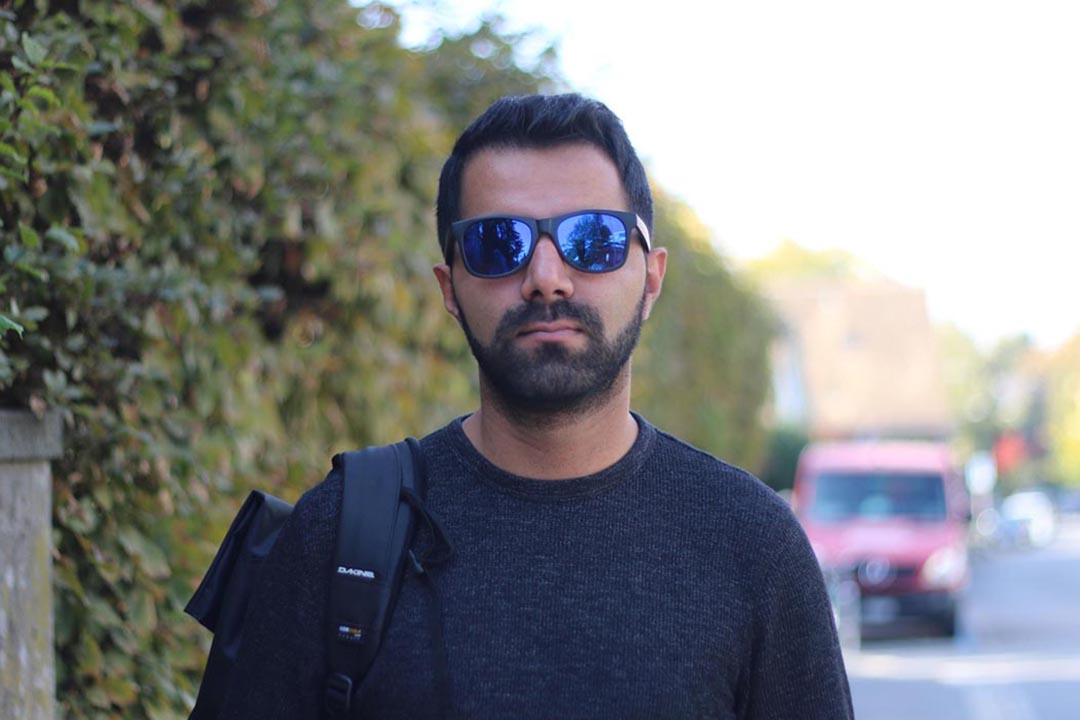} \\
			\includegraphics[width=0.34\linewidth]{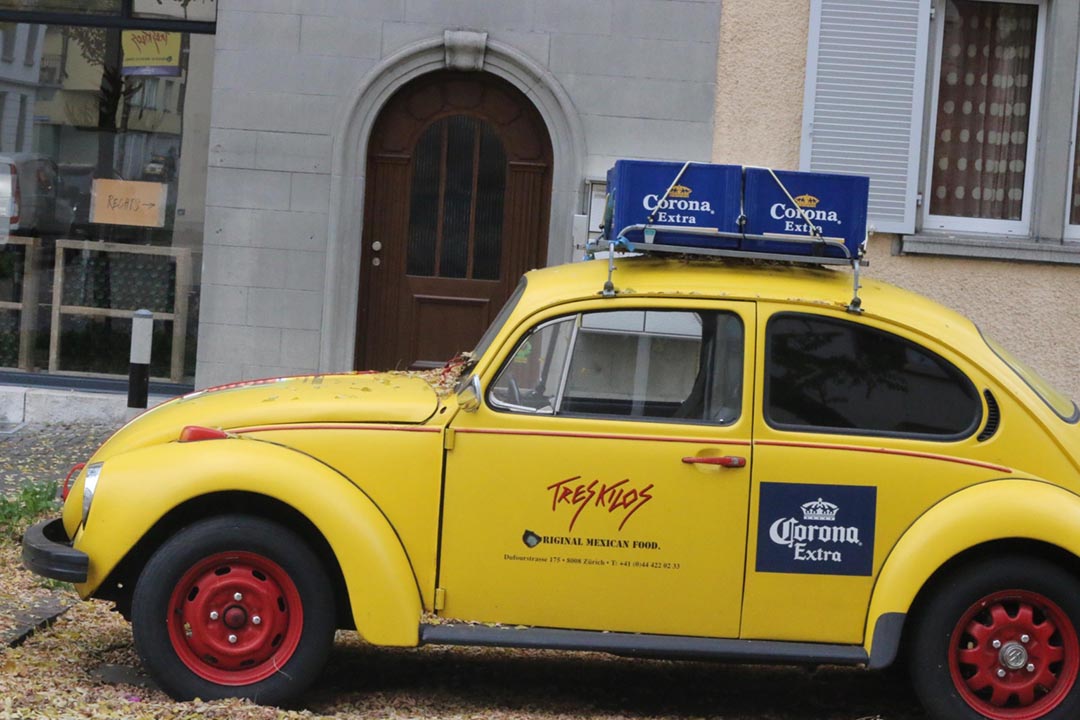}&
			\includegraphics[width=0.34\linewidth]{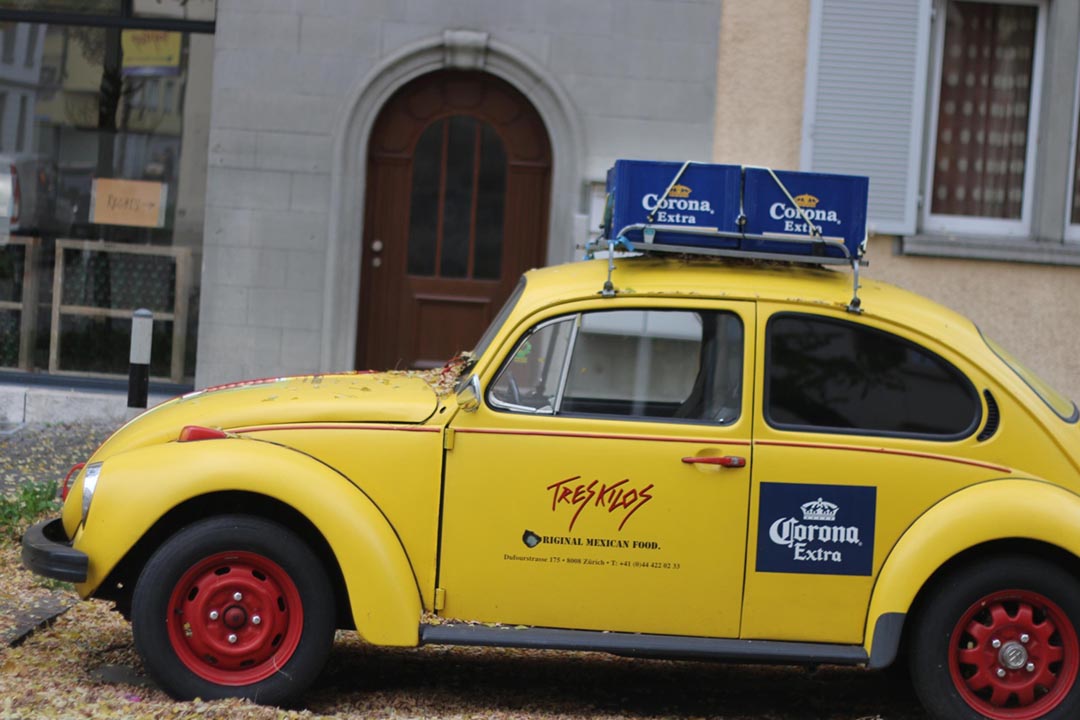}& \hspace{0.8mm}
			\includegraphics[width=0.34\linewidth]{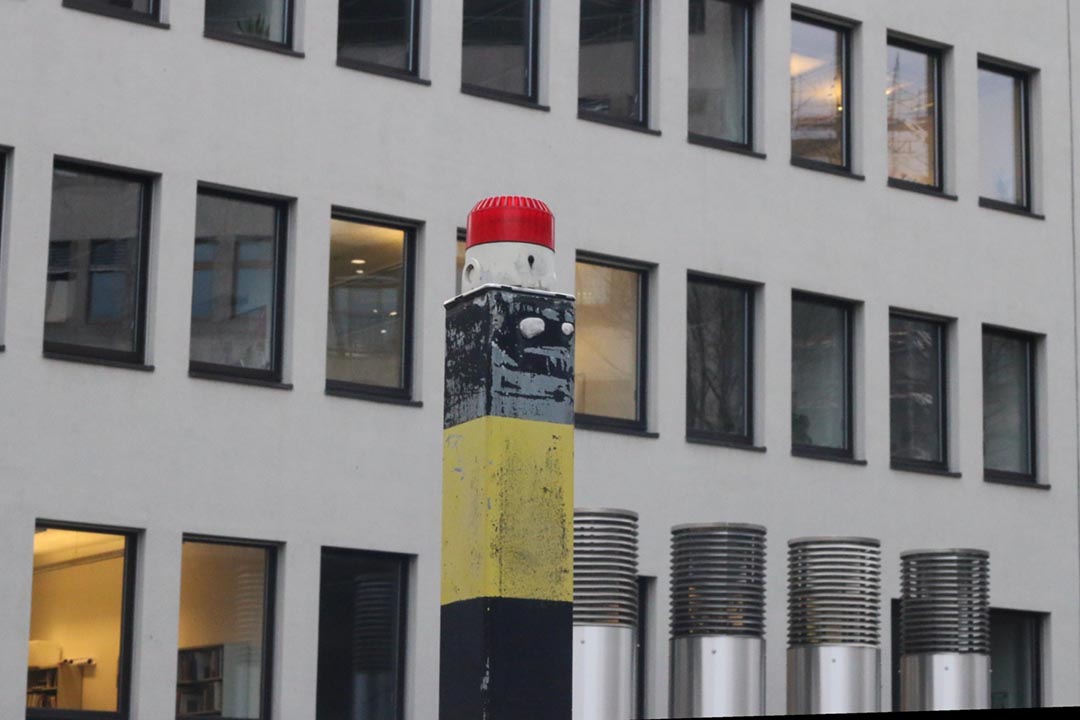}&
			\includegraphics[width=0.34\linewidth]{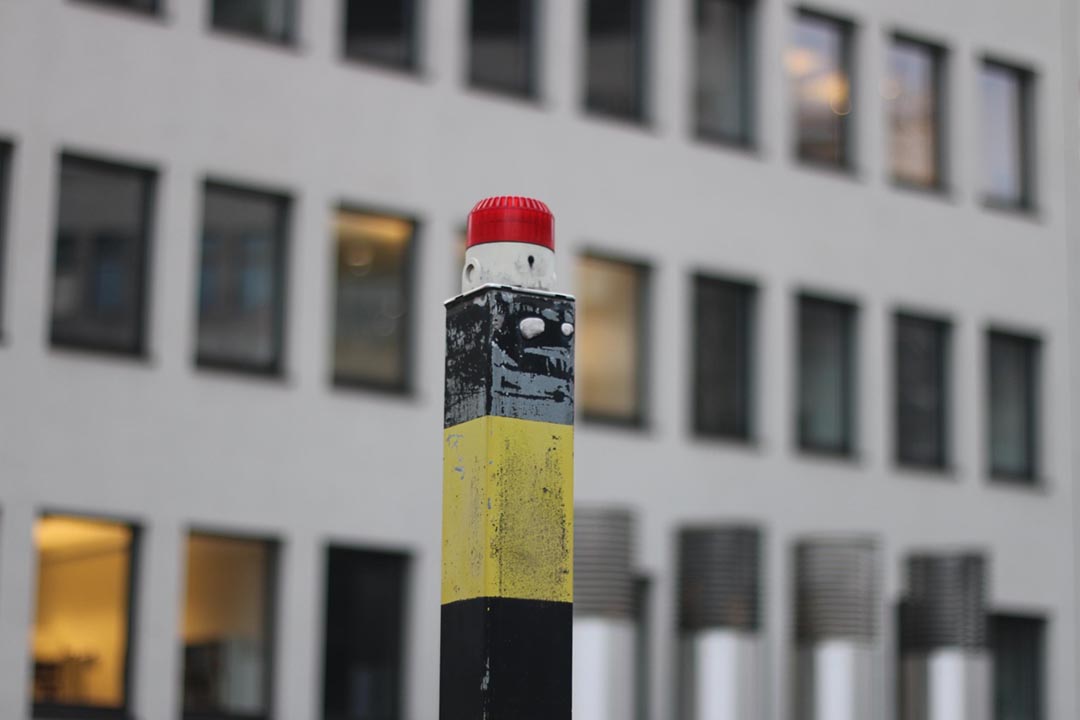}& \hspace{0.8mm}
			\includegraphics[width=0.34\linewidth]{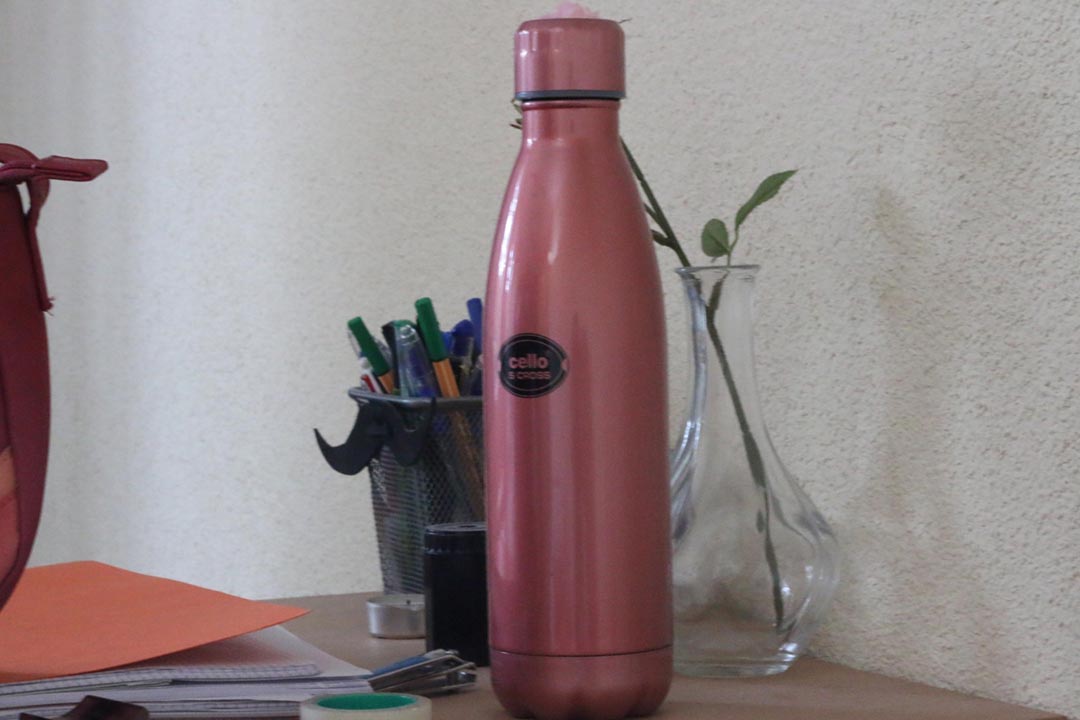}&
			\includegraphics[width=0.34\linewidth]{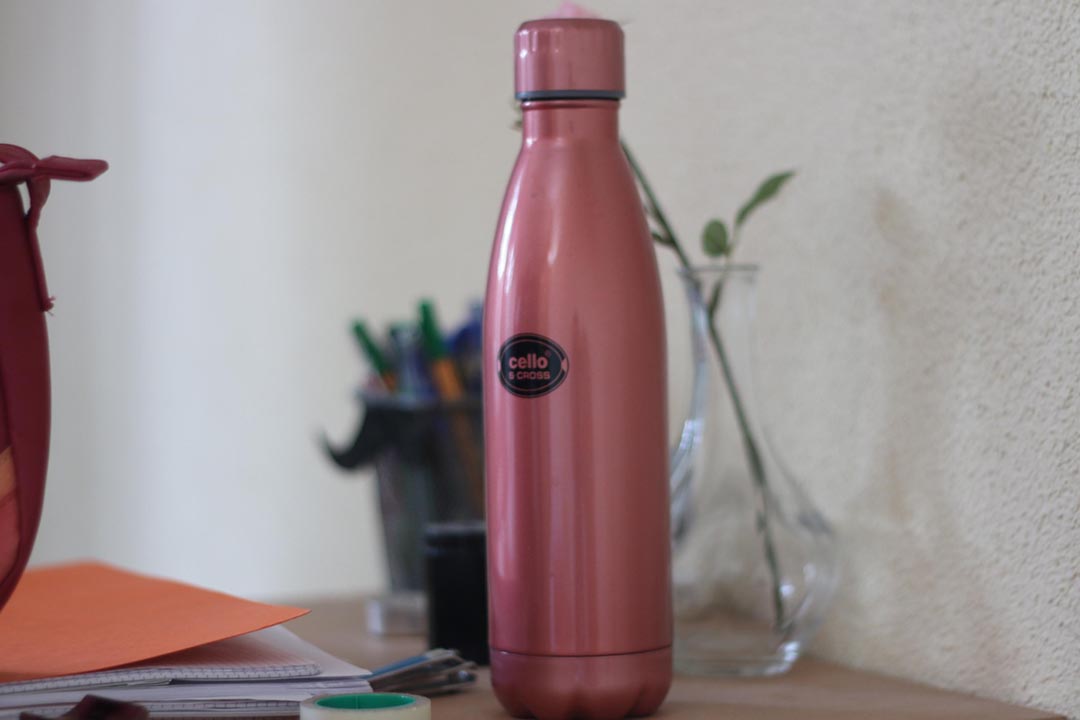} \\
			\includegraphics[width=0.34\linewidth]{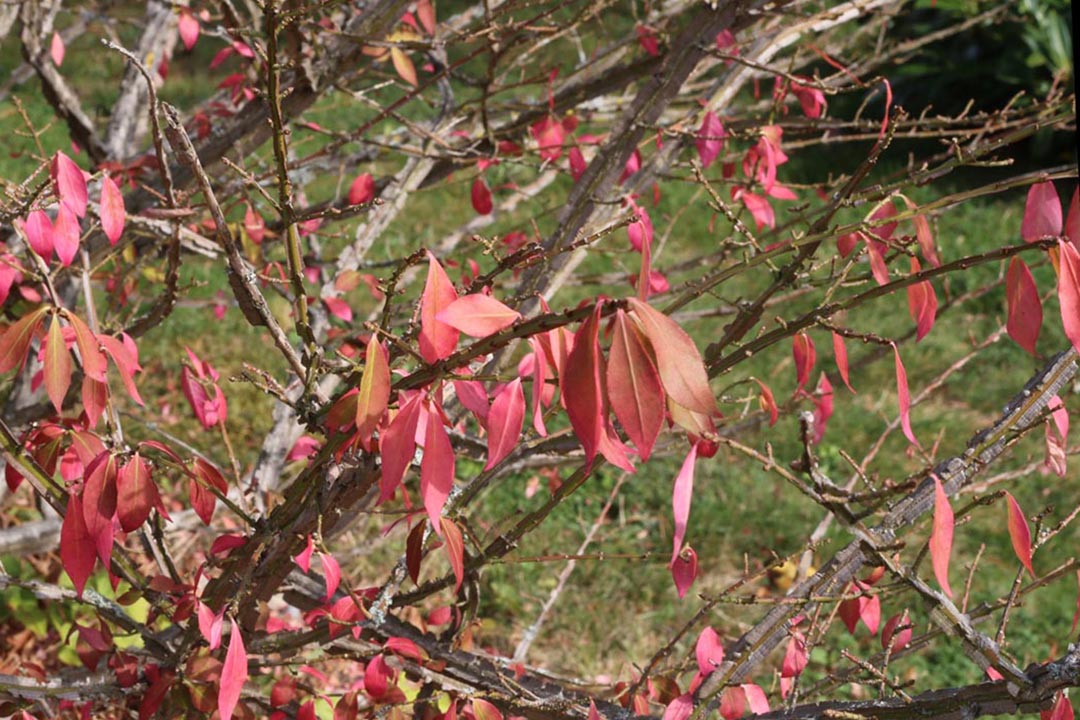}&
			\includegraphics[width=0.34\linewidth]{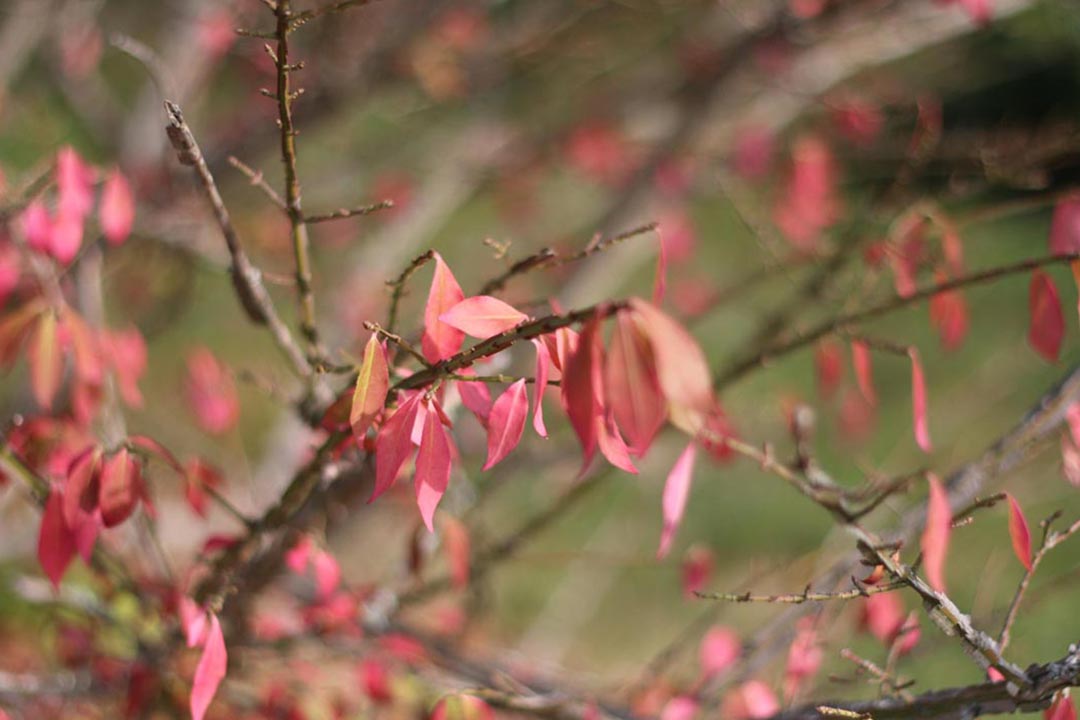}& \hspace{0.8mm}
			\includegraphics[width=0.34\linewidth]{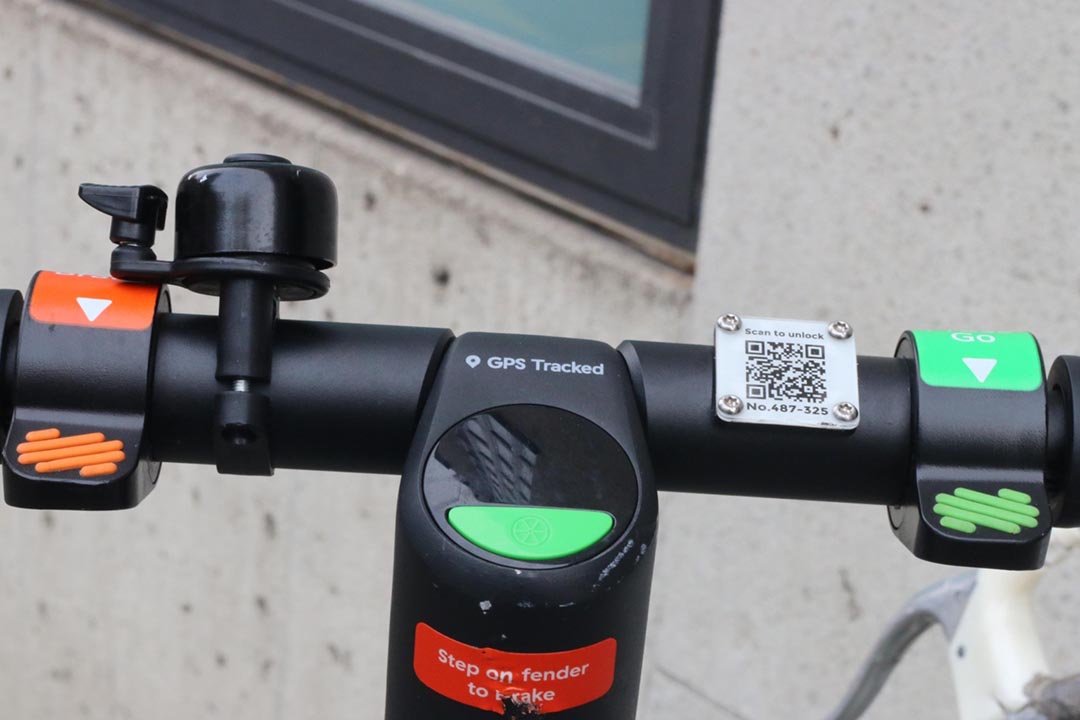}&
			\includegraphics[width=0.34\linewidth]{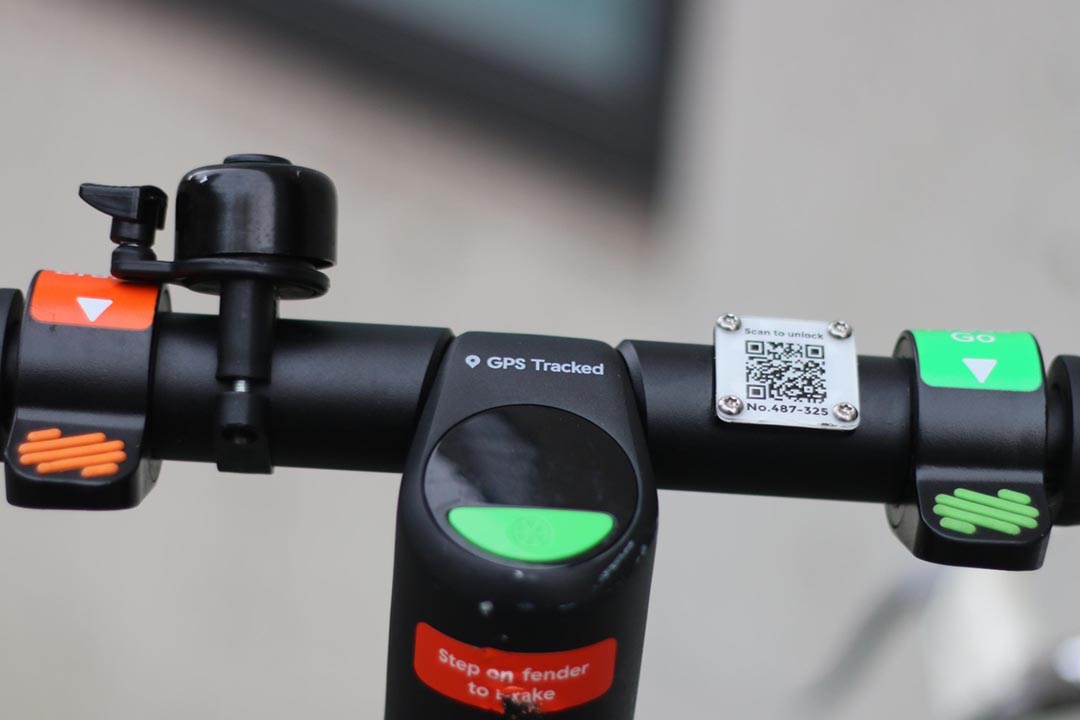}& \hspace{0.8mm}
			\includegraphics[width=0.34\linewidth]{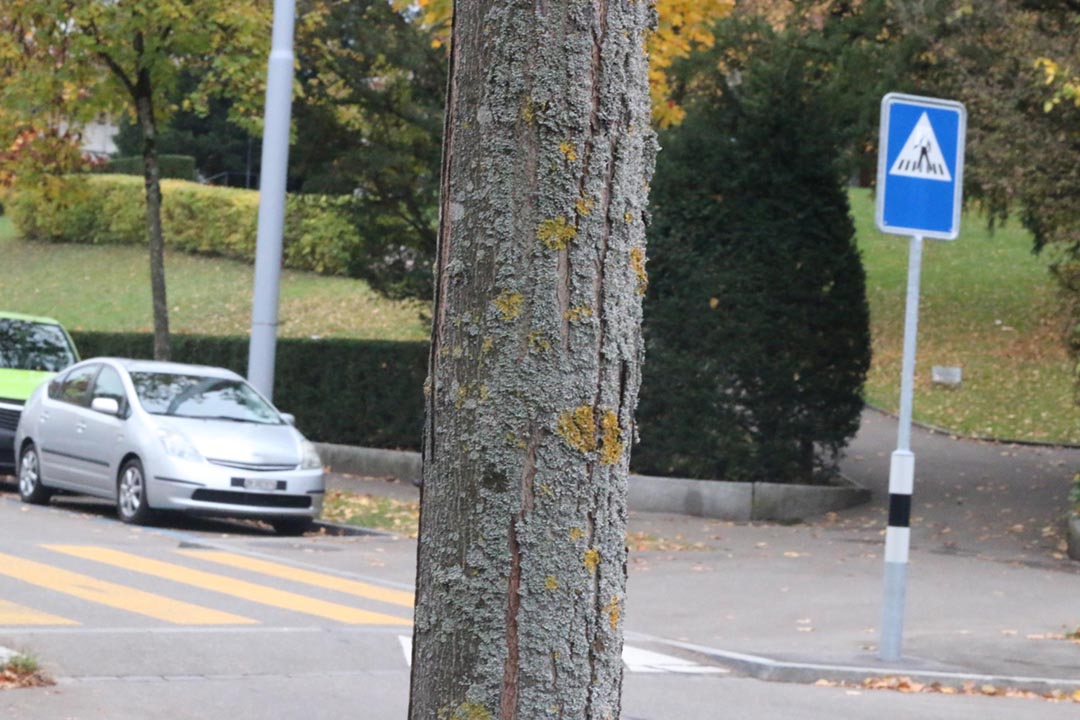}&
			\includegraphics[width=0.34\linewidth]{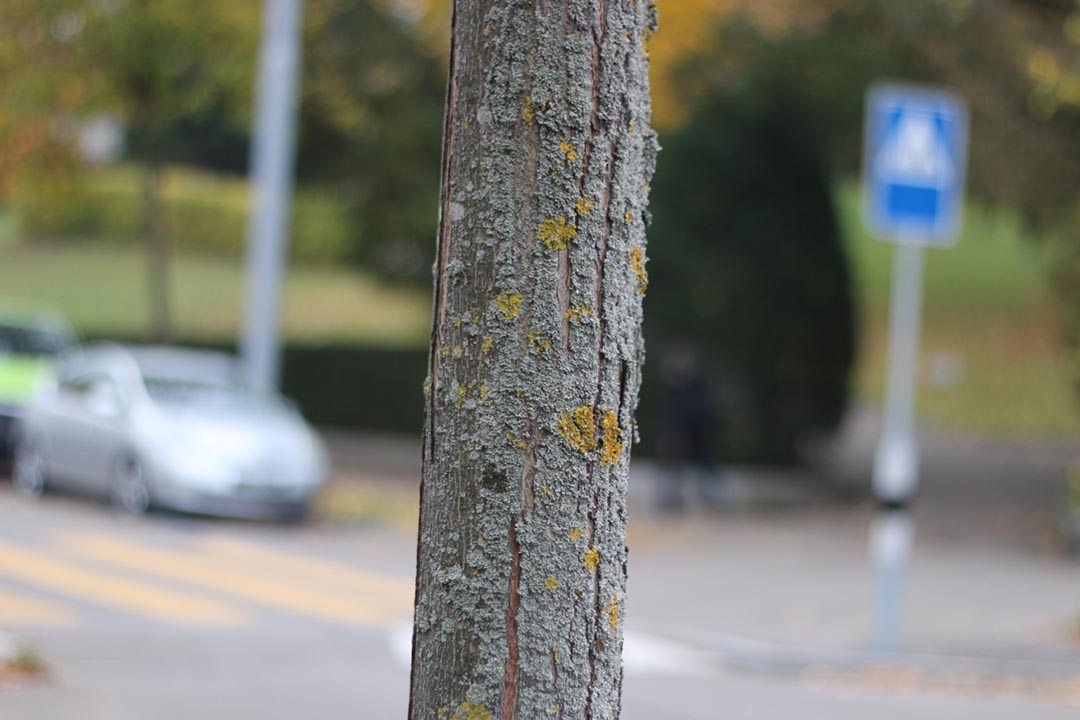} \\
			\includegraphics[width=0.34\linewidth]{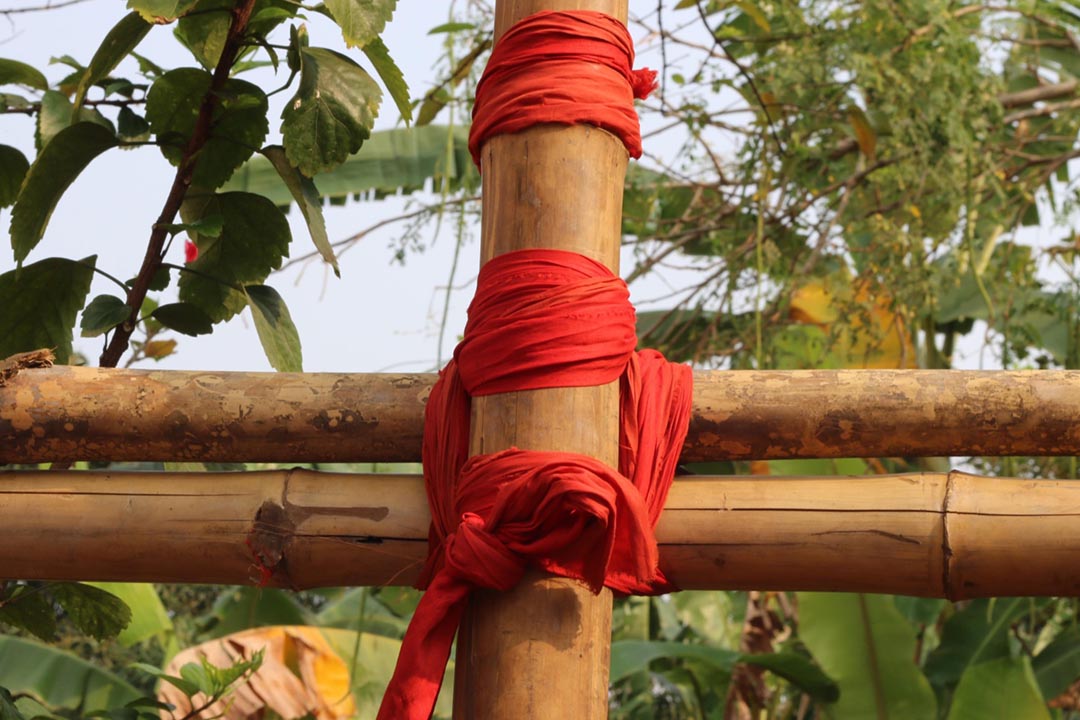}&
			\includegraphics[width=0.34\linewidth]{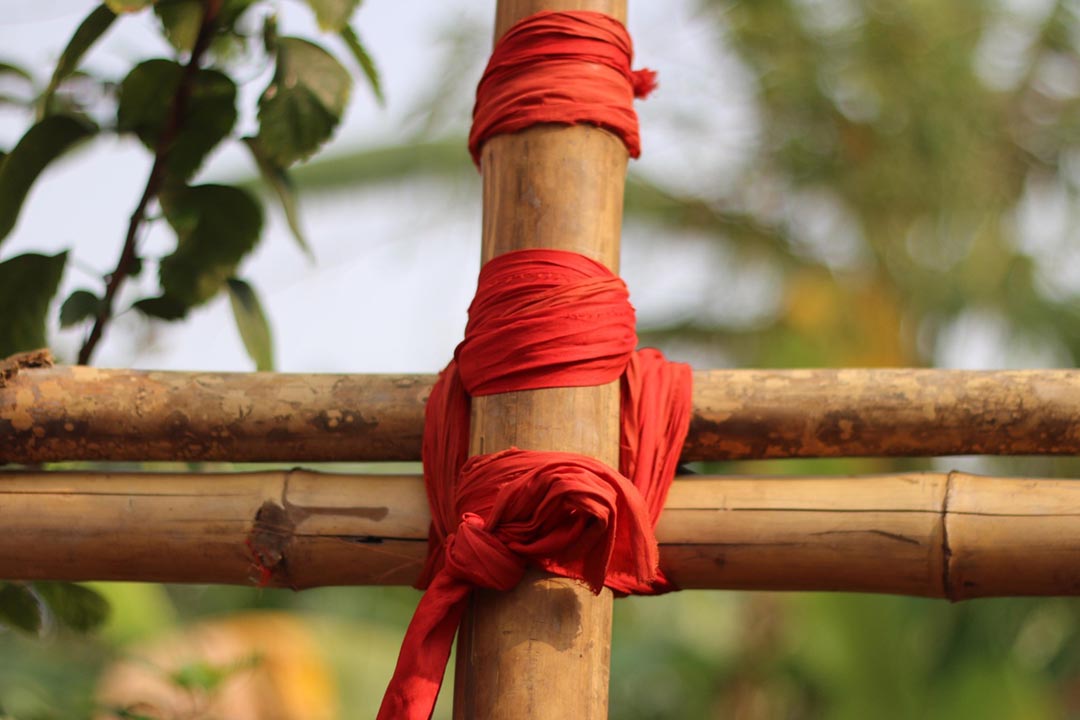}& \hspace{0.8mm}
			\includegraphics[width=0.34\linewidth]{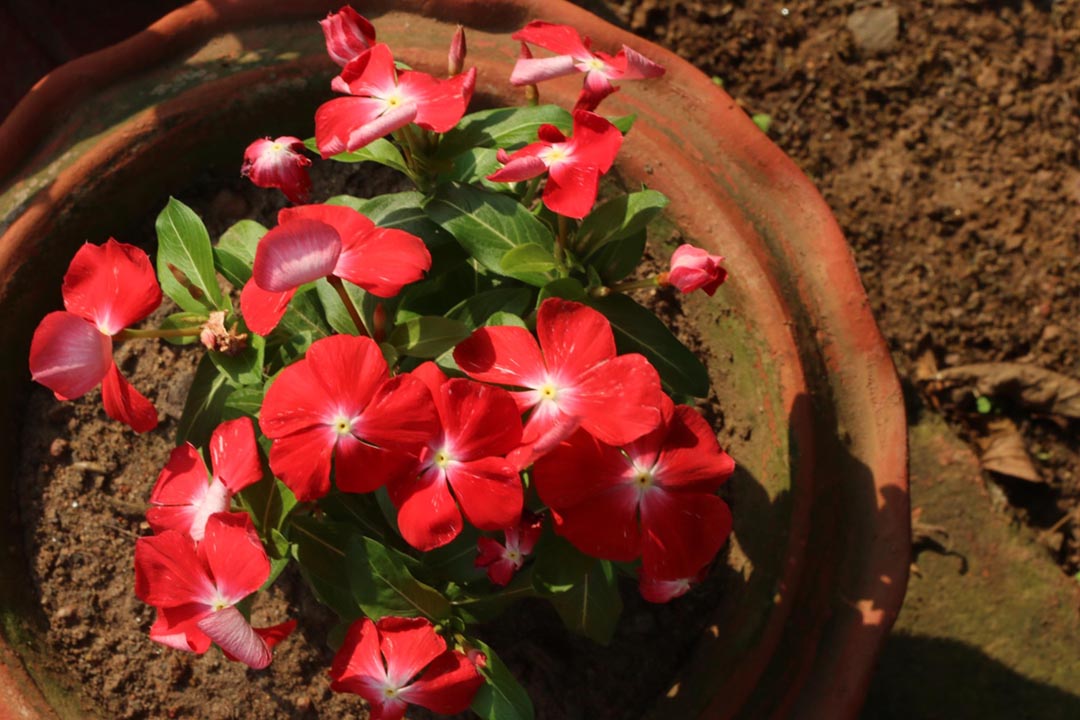}&
			\includegraphics[width=0.34\linewidth]{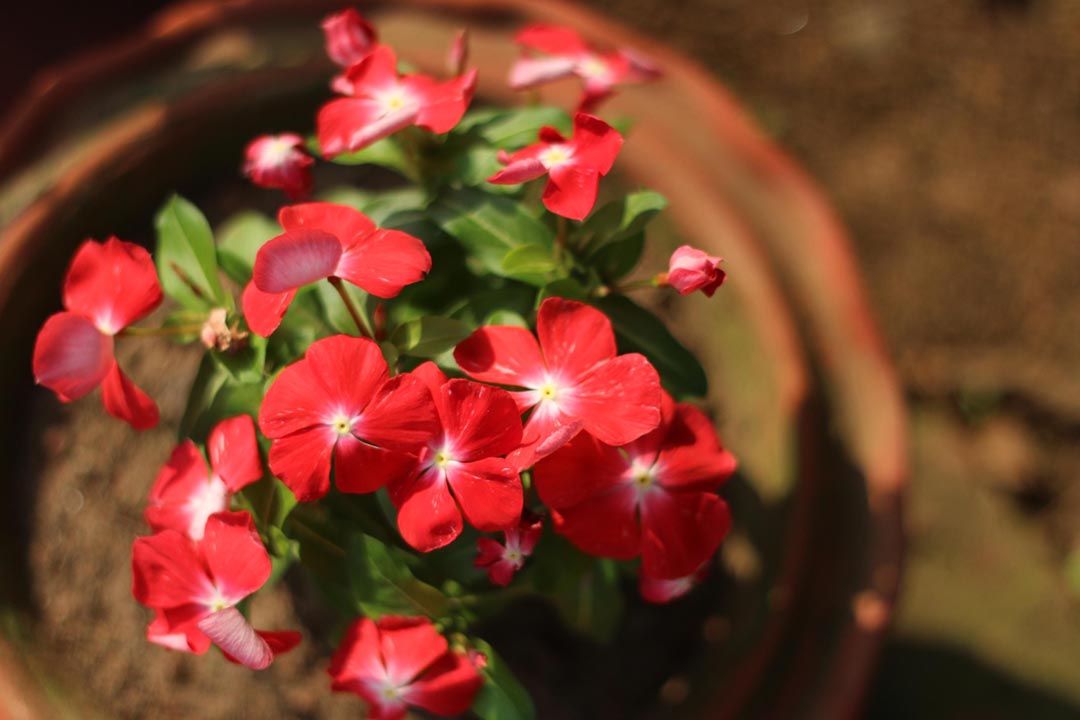}& \hspace{0.8mm}
			\includegraphics[width=0.34\linewidth]{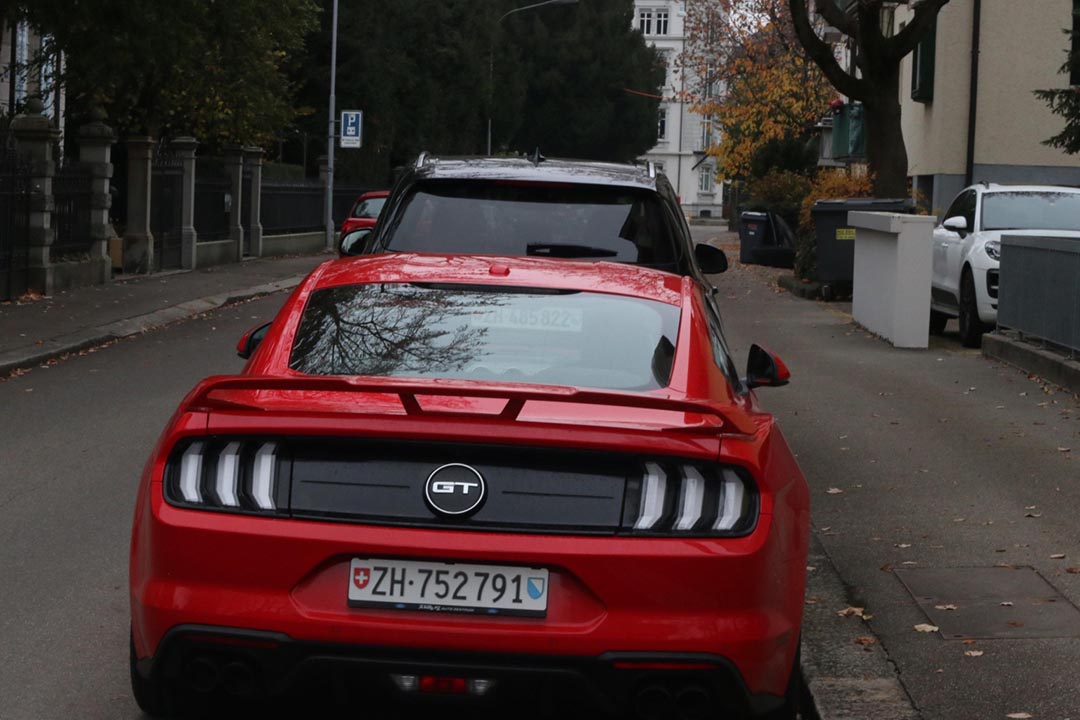}&
			\includegraphics[width=0.34\linewidth]{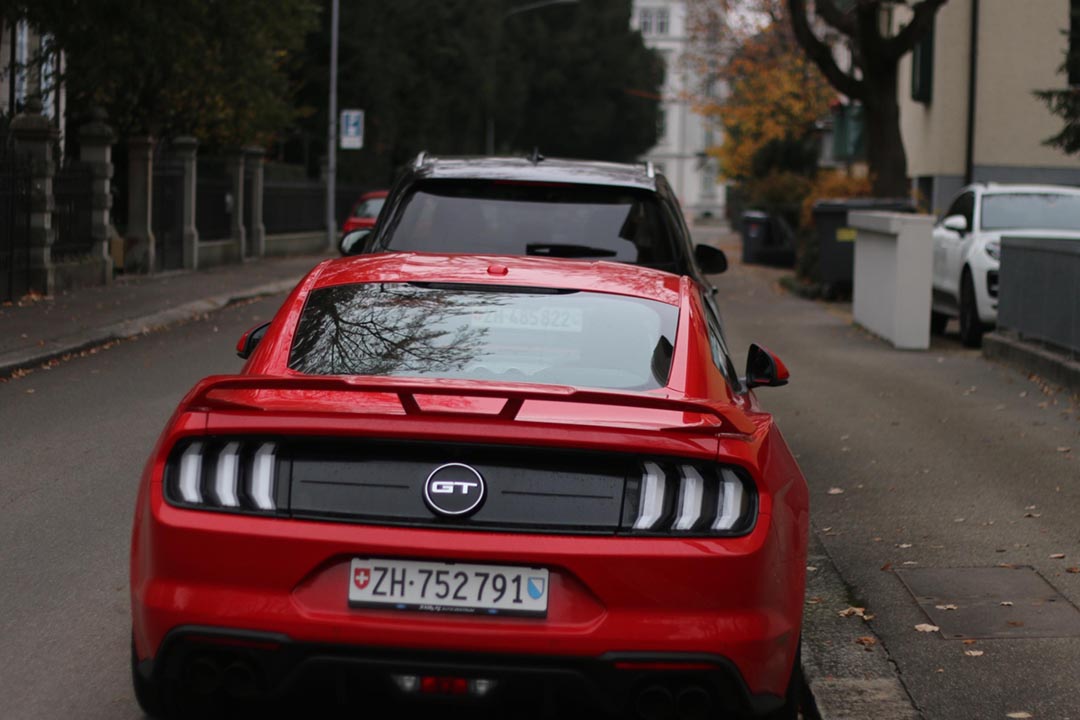} \\
		\end{tabular}
	}
	\vspace{2.0mm}
	\caption{Sample wide and shallow depth-of-field image pairs from the EBB! dataset.}
	\label{fig:example_photos}
	\end{figure*}
	
	Bokeh is a widely employed photographic technique used to emphasize the primary subject within an image by selectively blurring out-of-focus regions. Due to the physical constraints of mobile camera systems, the generation of pronounced Bokeh effects through optical means is limited. Consequently, computational approaches based on computer vision are commonly employed on mobile devices to achieve this effect. This topic has gained significant attention in recent years, and one of the most widely adopted approaches involves segmenting the primary subject within the image and subsequently applying blur to the background regions~\cite{shen2016automatic,shen2016deep,zhu2017fast}. An alternative approach for this task involves applying spatially varying blur guided by a predicted depth map~\cite{Hernandez2014Lens,ha2016high,yu20143d}, which can be estimated using cues such as the parallax effect or stereo vision~\cite{barron2015fast,fausto2022depth}. An end-to-end deep learning-based solution for this task and the corresponding \textit{EBB!} bokeh effect rendering dataset was proposed in~\cite{ignatov2020rendering}, where the authors developed a neural network capable of transforming wide to shallow depth-of-field images automatically. Many other solutions using this dataset were presented in~\cite{ignatov2019aimBokeh,ignatov2020aimBokeh,qian2020bggan,dutta2021depth,dutta2021stacked,wang2022rendering,wang2022rendering,zheng2022constrained,peng2022bokehme}. However, a primary limitation of these approaches is that they are typically focused on optimizing the restoration quality, while neglecting the computational efficiency required for mobile platforms, where resource constraints are a critical consideration. In this challenge, we directly address this problem and propose the participants to design bokeh effect rendering models that can run on recent smartphone GPUs.
		
	Designing deep learning models that run efficiently on mobile devices~--- especially across different AI accelerators like NPUs~--- is a complex challenge. It demands careful analysis of hardware constraints such as limited operator support, restricted memory capacity and bandwidth, reduced accuracy for quantized models and specific driver behavior of NPUs. Even when certain layers or operations are technically supported, they may be executed inefficiently due to constraints related to NPU hardware architecture or its driver implementation, and thus create performance bottlenecks during inference. A striking example here would be the Google Tensor NPU present in all recent Google Pixel smartphones that, despite having quite high theoretical peak performance, is unable to efficiently accelerate the vast majority of even simplistic CNN-based models~\cite{ignatov2025MAISR}. As a result, achieving low latency and energy efficiency often requires partial or complete redesigns of model architectures. For a more detailed discussion of these challenges and the performance of modern mobile AI accelerators we refer to~\cite{ignatov2019ai,ignatov2018ai}. Overall, all these limitations require various adaptations of the standard deep learning models for their efficient deployment on mobile NPUs, including conventional optimizations like 16-bit / 8-bit~\cite{chiang2020deploying,jain2019trained,jacob2018quantization,yang2019quantization,li2021mqbench,nagel2021white,bondarenko2021understanding,siddegowda2022neural,tan2024mobilequant,lin2025awq} and low-bit~\cite{cai2020zeroq,uhlich2019mixed,banner2019post,ignatov2020controlling,liu2018bi,zhuo2022empirical,bhalgat2020lsq+,kim2023memory,dettmers2023case,bondarenko2024low,li2025memory} quantization, network pruning and compression~\cite{chiang2020deploying,li2019learning,
		liu2019metapruning,obukhov2020t,kim2021pqk,hawks2021ps,zheng2022model,xu2023sparsebytenn,kuzmin2023pruning,wang2024towards}, NPU-specific adaptations, platform-aware neural architecture search~\cite{howard2019searching,tan2019mnasnet,wu2019fbnet,
		wan2020fbnetv2,mills2021profiling,chu2021discovering,zhan2021achieving,wu2022compiler,chitty2022neural,yoshihama2023hardware}, \etc.
	
	In this Mobile AI Challenge, the participants were proposed to develop efficient deep learning shallow depth-of-field rendering models that can bokeh effect to 1024$\times$1024 pixel photos while running on smartphone GPUs. For this, the participating teams were provided with the EBB! dataset containing 5K shallow / wide depth-of-field image pairs collected in the wild with the Canon 7D DSLR camera and 50mm f/1.8 fast lens. The runtime of the models was evaluated on mobile GPUs present in the Snapdragon 8 Elite Gen 5 and the Dimensity 9500 chipsets. Each submission was evaluated based on both image fidelity and runtime efficiency, thus balancing reconstruction quality with model efficiency. All solutions developed during this challenge are fully compatible with the LiteRT~\cite{LiteRT2025} (former TensorFlow Lite) framework, enabling deployment on a variety of Linux and Android-based IoT platforms, smartphones, and edge devices.
	
	\smallskip
	
	%\vspace{1.2mm}
	
	This challenge is a part of the \textit{MAI 2026 Workshop and Challenges} consisting of the following competitions:
	
	%\vspace{0.2mm}
	
	%\small
	
	\begin{itemize}
		\item 4K Image Super-Resolution on Mobile NPUs~\cite{ignatov2025sr4k}
		\item Real-Time Video Super-Resolution on Smartphone GPUs~\cite{ignatov2025srvideo}
		\item Efficient Image Denoising on Smartphone GPUs~\cite{ignatov20254denoising}
		\item RGB Photo Enhancement on Smartphone GPUs~\cite{ignatov2025rgb}
		\item Learned Smartphone ISP on Mobile GPUs~\cite{ignatov2025isp}
		\item Bokeh Effect Rendering on Smartphone GPUs%~\cite{ignatov2025bokeh}
		\item Efficient LLMs for On-Device Deployment
		\item Adapting Stable Diffusion for Efficient On-Device Inference
	\end{itemize}
	
	\normalsize
	
	%\vspace{0.8mm}
	
	\noindent The results and solutions obtained in the previous \textit{Mobile AI Challenges} are described in the following papers:
	
	%\small
	
	\begin{itemize}
		\item Image Super-Resolution on Mobile NPUs~\cite{ignatov2021real,ignatov2022efficient,ignatov2025MAISR}
		\item Learned ISP on Mobile NPUs and GPUs~\cite{ignatov2021learned,ignatov2022learned,ignatov2025MAIRAW}
		\item Video Super-Resolution on Mobile GPUs~\cite{romero2021real,ignatov2022power}
		\item Image Denoising on Mobile GPUs~\cite{ignatov2021fastDenoising}
		\item Bokeh Effect Rendering on Mobile GPUs~\cite{ignatov2022realistic}
		\item Camera Scene Detection on Smartphones~\cite{ignatov2021fastSceneDetection,pouget2021fast}
		\item RGB Photo Enhancement on Mobile GPUs~\cite{ignatov2025MAIRGB}
		\item Depth Estimation on Mobile Devices~\cite{ignatov2021fastDepth,ignatov2022efficient}
	\end{itemize}
	
	\normalsize
	%%%%%%%%% Challenge %%%%%%%%%
	
	\begin{figure*}[t!]
		\centering
		\setlength{\tabcolsep}{1pt}
		\resizebox{0.96\linewidth}{!}
		{
			\includegraphics[width=1.0\linewidth]{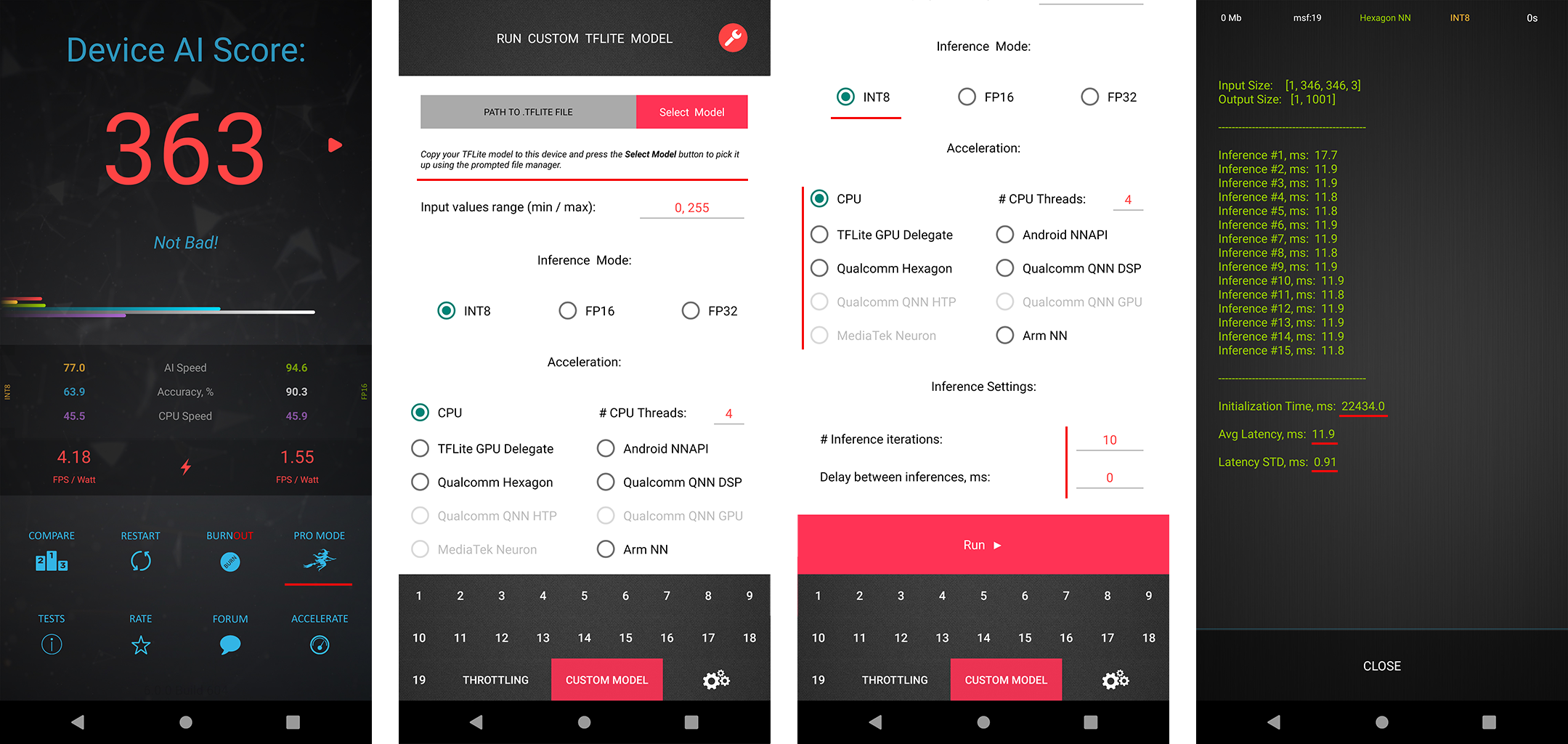}
		}
		\vspace{0.2cm}
		\caption{Loading and running custom TensorFlow Lite models with AI Benchmark application. The currently supported acceleration options include Qualcomm QNN, Hexagon NN, MediaTek Neuron, TFLite GPU, Android NNAPI and ARM NN delegates as well as CPU inference (LiteRT / XNNPACK backends). The latest app version can be downloaded at \url{https://ai-benchmark.com/download}}
		\label{fig:ai_benchmark_custom}
	\end{figure*}

	\section{Challenge}
	
	To design an efficient and practical solution for mobile-related tasks, the following key components are essential:
	
	%To develop an efficient and practical solution for mobile-related tasks, one needs the following major components:
	
	\begin{enumerate}
		\item A high-quality and large-scale dataset that can be used to train and evaluate the solution;
		\item An efficient way to check the runtime and debug the model locally without any constraints;
		%\item An ability to regularly test the runtime of the designed neural network on the target mobile platform or device.
	\end{enumerate}
	
	This challenge addresses the above issues. Real training data, tools, and runtime evaluation options provided to the challenge participants are described in the next sections.
	
	\subsection{Dataset}
	
	One of the biggest challenges in the bokeh rendering task is to get high-quality real data that can be used for training deep models. To tackle this problem, in this challenge we use a popular large-scale \textit{Everything is Better with Bokeh!} (EBB!) dataset~\cite{ignatov2020rendering} containing more than 10 thousand images collected in the wild. By controlling the aperture size of the lens, images with shallow and wide depth-of-field were taken. In each photo pair, the first image was captured with a narrow aperture (f/16) that results in a normal sharp photo, whereas the second one was shot using the highest aperture (f/1.8) leading to a strong bokeh effect. The photos were taken during the daytime in a wide variety of places and in various illumination and weather conditions. The photos were captured in automatic mode, the default settings were used throughout the entire collection procedure. An example set of collected images is presented in Figure~\ref{fig:example_photos}.
	
	The captured image pairs are not aligned exactly, therefore they were first matched using SIFT keypoints and RANSAC method same as in~\cite{ignatov2017dslr}. The resulting images were then cropped to their intersection part and downscaled so that their final height is equal to 1024 pixels. From the resulting 10 thousand images, 200 image pairs were reserved for testing, while the other 4.8 thousand photo pairs can be used for training and validation.
	
		\begin{table*}[t!]
		\centering
		\resizebox{\linewidth}{!}
		{
			\begin{tabular}{l|c|cc|cccc|ccccc|c}
				\hline
				Team \, & \, Author \, & \, Framework \, & \, Model Size, \, & \, PSNR$\uparrow$ \, & \, SSIM$\uparrow$ \, & \, LPIPS$\downarrow$ \, & \, MOS$\uparrow$ \, & \multicolumn{2}{c}{\, Snapdragon 8 Elite Gen 5\,} & \multicolumn{2}{c}{\, Dimensity 9500\,} & Avg. GPU & \, Final Score \\
				& & & \small{KB} & & & & & \, \small{GPU, ms $\downarrow$} \, & \, \small{NPU, ms $\downarrow$} \, &\, \small{GPU, ms $\downarrow$} \, & \, \small{NPU, ms $\downarrow$} \, &  \small{Runtime, ms $\downarrow$} & \\
				\hline
				\hline
				ZX VIP & realfake & TensorFlow & 1797 & 22.58 & 0.868 & 0.254 & 6.5 & 19.7 & 16.8 & 42.6 & 11 & 29 & 282 \\
				Motong-AI-Studio \, & Chinatownwhite & PyTorch & 1858 & 23.83 & 0.891 & 0.213 & 6.7 & 1826 & \small{Failed} & 2801 & \small{Failed} & 2262 & 4.78 \\
				AVC2 & AVC2 & PyTorch & 34.1 & 23.54 & 0.868 & 0.315 & 1.5 & 16.6 & 17.2 & 38.3 & \small{Failed} & 25.2 & 0.32 \\
				Manis & DingyuLai & PyTorch & 338 & 19.52 & 0.848 & 0.384 & 1.1 & 129 & 43.2 & 191 & \small{Failed} & 157 & 0.03 \\
				UCAS ICT & cblks & PyTorch & 11788 & 22.93 & 0.813 & 0.332 & 1.7 & 204053 & \small{Failed} & 179710 & \small{Failed} & 191495 & 0 \\
				\hline
			\end{tabular}
		}
		\vspace{2.6mm}
		\caption{\small{Mobile AI 2026 Bokeh Effect Rendering challenge results and final rankings. During the runtime measurements, the models were processing photos of resolution 1024$\times$1024 pixels on the Snapdragon 8 Elite Gen 5 and Dimensity 9500 SoCs. Team \textit{ZX VIP} is the challenge winner.}}
		\label{tab:results}
		%\vspace{-1.2mm}
	\end{table*}
	
	\subsection{Local Runtime Evaluation}
	
	When developing AI solutions for mobile devices, it is vital to be able to test the designed models and debug all emerging issues locally on available devices. For this, the participants were provided with the \textit{AI Benchmark} application~\cite{ignatov2018ai,ignatov2019ai} that allows to load any custom TensorFlow Lite model and run it on any Android device with all supported acceleration options. This tool contains the latest versions of the \textit{Qualcomm QNN, MediaTek Neuron, Hexagon NN, TFLite GPU, Android NNAPI, Samsung ENN, Amlogic AML} and \textit{Arm NN} delegates, therefore supporting all current mobile platforms and providing the users with the ability to execute neural networks on smartphone NPUs, APUs, DSPs, GPUs and CPUs.
	
	\smallskip
	
	To load and run a custom TensorFlow Lite (LiteRT) model, one needs to follow the next steps:
	
	\begin{enumerate}
		\setlength\itemsep{0mm}
		\item Download AI Benchmark from the official website\footnote{\url{https://ai-benchmark.com/download}} or from Google Play\footnote{\url{https://play.google.com/store/apps/details?id=org.benchmark.demo}} and run its standard tests.
		\item After the end of the tests, enter the \textit{PRO Mode} and select the \textit{Custom Model} tab there.
		\item Put the exported TFLite (LiteRT) model into the \textit{Download} folder of the device.
		\item Select mode type \textit{(INT8, FP16, or FP32)}, the desired acceleration / inference options and run the model.
	\end{enumerate}
	
	\noindent These steps are also illustrated in Fig.~\ref{fig:ai_benchmark_custom}. The instructions on how to generate TFLite model from PyTorch, TensorFlow and Keras pre-trained models were provided in the MAI Workshop GitHub repository~\footnote{\url{https://github.com/aiff22/MAI-2025-Workshop}}.
	
	\subsection{Runtime Evaluation on the Target Platform}
	
	In this challenge, we use two flagship mobile SoCs as our target evaluation platforms: \textit{Qualcomm Snapdragon 8 Elite Gen 5} and \textit{MediaTek Dimensity 9500} chipsets with the \textit{Adreno 840} and \textit{Arm Mali G1-Ultra MC12} GPUs, respectively, that can be found in numerous flagship smartphones. The models were parsed and accelerated using the TFLite GPU delegate~\cite{lee2019device} that demonstrated the best runtime results on both platforms. NPU runtimes provided for reference were obtained by running the models with the Qualcomm QNN and MediaTek Neuron TFLite delegates on the Snapdragon 8 Elite Gen 5 and the Dimensity 9500 SoCs. All final solutions were tested using the aforementioned AI Benchmark application.
	
	\subsection{Challenge Phases}
	
	The challenge consisted of the following phases:
	
	\vspace{-0.8mm}
	\begin{enumerate}
		\item[I.] \textit{Development:} the participants get access to the data and AI Benchmark app, and are able to train the models and evaluate their runtime locally;
		\item[II.] \textit{Validation:} the participants can upload their models to the remote server to check the fidelity scores on the validation dataset, and to compare their results on the validation leaderboard;
		\item[III.] \textit{Testing:} the participants submit their final results, codes, TensorFlow Lite models, and factsheets.
	\end{enumerate}
	\vspace{-0.8mm}
	
	\subsection{Scoring System}
	
	All solutions were evaluated using the following metrics:
	
	%\vspace{-0.8mm}
	\begin{itemize}
		\setlength\itemsep{-0.2mm}
		\item Peak Signal-to-Noise Ratio (PSNR) measuring fidelity score,
		\item Structural Similarity Index Measure (SSIM) and LPIPS~\cite{zhang2018unreasonable} (proxy for perceptual score),
		\item Mean Opinion Score (MOS) obtained from a user study and used to evaluate the perceived aesthetic quality of the rendered bokeh effect,
		\item The runtime on the target Snapdragon 8 Elite Gen 5 and Dimensity 9500 GPU.
	\end{itemize}
	%\vspace{-0.8mm}
	
	The score of each final submission was evaluated based on the next formula ($C$ is a constant normalization factor):
	
	\smallskip
	\begin{equation*}
		\text{Final Score} \,=\, \frac{2^{2 \cdot \text{MOS}}}{C \cdot \text{runtime}},
	\end{equation*}
	\smallskip
	
	During the final challenge phase, the participants did not have access to the test dataset. Instead, they had to submit their final TensorFlow Lite models that were subsequently used by the challenge organizers to check both the runtime and the fidelity results of each submission under identical conditions. This approach solved all the issues related to model overfitting, reproducibility of the results, and consistency of the obtained runtime / accuracy values.
	
	%-------------------------------------------------------------------------
	\section{Challenge Results}
	
	In this challenge, 5 teams entered the final phase and submitted their results, TFLite models, codes, executables and factsheets. Table~\ref{tab:results} summarizes the final challenge results for both tracks and report PSNR, SSIM and runtime numbers for the valid solutions on the final test dataset and on the target evaluation platform. The proposed methods are described in section~\ref{sec:solutions}, and the team members and affiliations are listed in Appendix~\ref{sec:apd:team}.
	
	%------------------------------------------------------------------------
	\section{Challenge Methods}
	\label{sec:solutions}
	
	\noindent This section describes solutions submitted by top teams participating in the final stage of the MAI 2026 Bokeh Effect Rendering challenge.
	
	\subsection{ZX VIP}
	
	\begin{figure*}[h!]
	\centering
	\setlength{\tabcolsep}{1pt}
	\resizebox{0.9\linewidth}{!}
	{
		\includegraphics[width=1.0\linewidth]{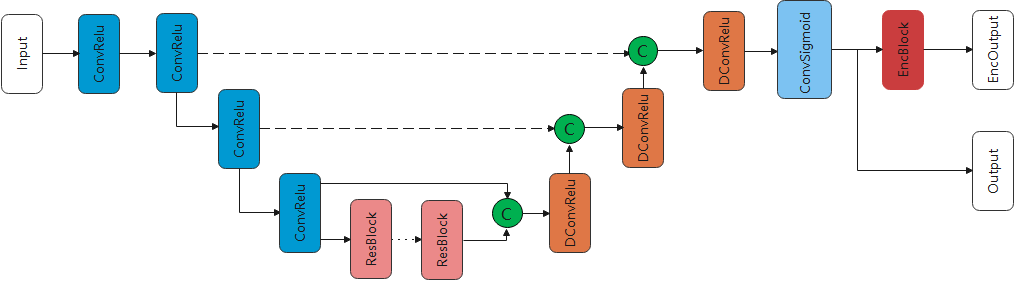}
		}
	\vspace{0.2cm}
	\caption{TinyUnet architecture proposed by team ZX VIP}
	\label{fig:ZX_VIP}
	\end{figure*}
	
	Team ZX VIP proposed the TinyUnet~\cite{biao2026LiteBokeh} model which architecture is demonstrated in Fig.~\ref{fig:ZX_VIP}. This U-net based model contains 4 residual blocks, and transposed convolution block is used instead of direct bilinear upsampling to improve the performance of our network. In addition, an enhancement module was added to the above network to improve the foreground blur problem.
	
	A two-phase training strategy was employed for the training process. In the first stage, the authors used the EBB! dataset to train end-to-end bokeh rendering by randomly cropping images into 1024$\times$1024 pixel blocks as input, the batch size was set to 16. The training phase utilized the following composite loss function comprising L1 loss, SSIM loss, and perceptual loss and spatially weighted calculations were performed based on the depth map generated by Depth Anything v2\cite{depth_anything_v2}:
	
	\smallskip
	
	$\mathcal{L}_{total}=10\cdot\mathcal{L}_{1}+0.1\cdot\mathcal{L}_{vgg19}+ 10\cdot(1 -\mathcal{L}_{SSIM}).$

	\smallskip
	
	Adam optimizer ($\beta_1 = 0.9$, $\beta_2 = 0.999$) with an initial learning rate of $10^{-4}$ and decaying learning rate scheduler was used (decaying every 120 epochs, for a total of 600 epochs of training). In the second phase, to improve the end-to-end foreground blurring issue, the authors added an enhancement module to make the foreground clearer, using only one residual block. The training dataset for this augmentation model uses the ground truth data from the DF2K dataset. Degradation techniques such as blurring, adding noise, and reducing contrast were employed. Pairwise training sets were constructed, and only L1 loss was used for training.

	\subsection{Motong AI Studio}
	
	\begin{figure*}[h!]
		\centering
		\setlength{\tabcolsep}{1pt}
		\resizebox{1.0\linewidth}{!}
		{
			\includegraphics[width=1.0\linewidth]{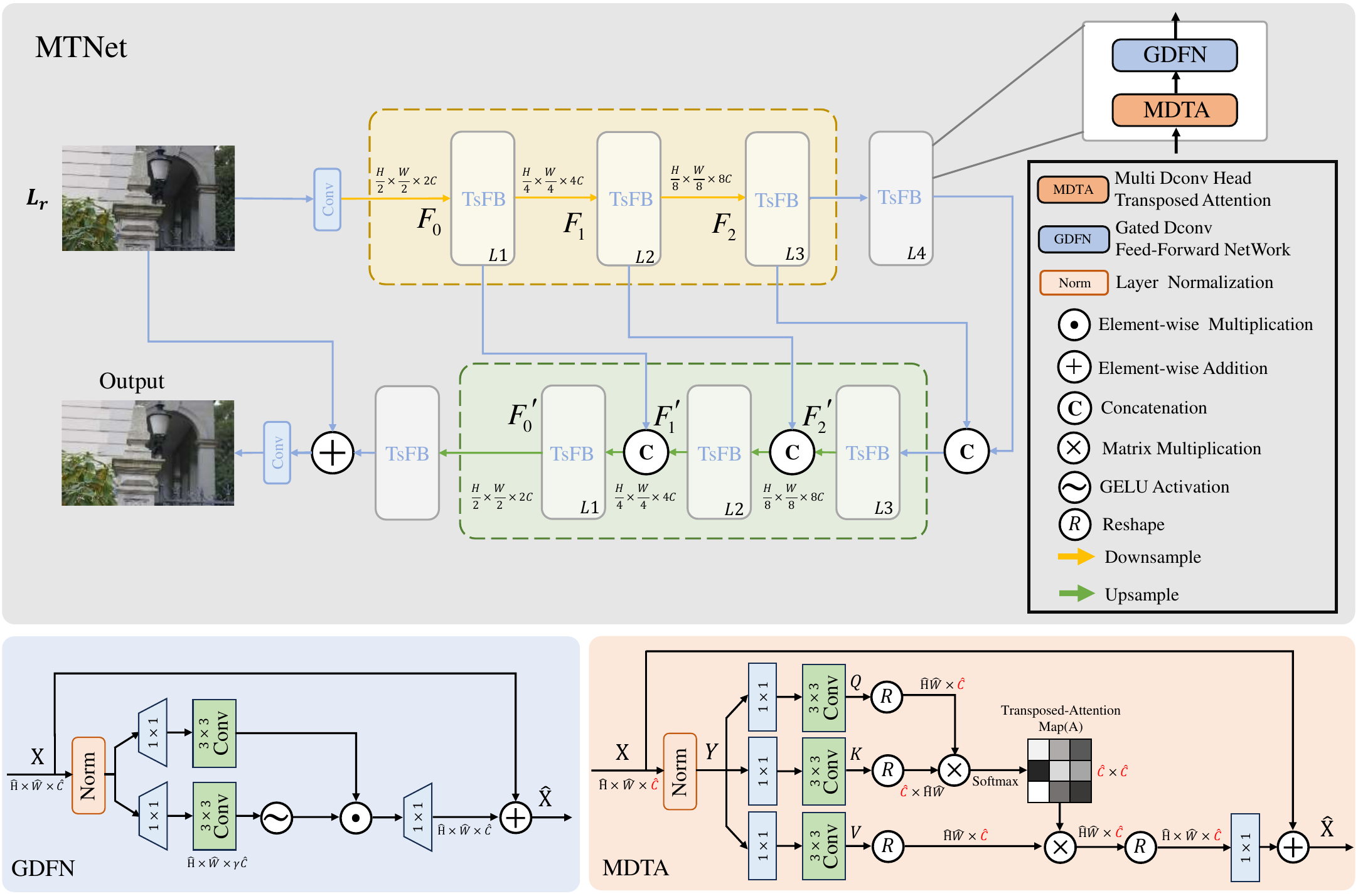}
		}
		\vspace{0.2cm}
		\caption{MTNet model proposed by team Motong AI Studio}
		\label{fig:MTNet}
	\end{figure*}
	
	Team Motong AI Studio proposed the MTNet model demonstrated in Fig.~\ref{fig:MTNet} that adopts the Restofrmer-based~\cite{zamir2022restormer} structure and has a multi-head attention mechanism. The encoder progressively downsamples the input feature maps, increasing channel dimensionality while extracting high-level contextual features through Transformer Blocks (TsFB), each one consisting of two subsequent \textit{Multi-Dconv Head Transposed Attention} (MDTA) and \textit{Gated Dconv Feed-Forward NetWork} (GDFN) modules. Residual connections and normalization layers are employed throughout to stabilize training and preserve information flow. The decoder symmetrically upsamples the feature maps, fusing them with corresponding encoder features via skip connections and concatenation to recover spatial details. The network thus jointly leverages multi-scale hierarchical representations, long-range dependencies, and localized convolutional inductive biases, making it well-suited for the considered bokeh effect rendering task.
	
	In order to obtain the global image information required in the Bokeh effect rendering task, this method uses Fourier frequency domain loss and increases the number of attention heads in the multi-head attention mechanism. The following loss function was used for training the model:
	
	\begin{equation*}
		\text{Loss} = L_1 + 0.01 \times \text{Loss}_{\text{freq}}
	\end{equation*}
	
	During the training, the authors adopted progressive learning, starting with a block size of $384 \times 384$ and a batch size of 11.  At iterations [32K, 64K, 156K], the block and batch sizes were updated to $\left[ (512\times512, 6), (768\times768, 2), (1024\times1024, 1) \right]$, respectively. Model parameters were updated using the AdamW optimizer with $\beta_1 = 0.9$, $\beta_2 = 0.999$, and a weight decay of $10^{-4}$ over 300K iterations, starting from an initial learning rate of $3 \times 10^{-4}$ and systematically decreasing to $10^{-6}$ using the cosine annealing strategy. The model was trained using a single Nvidia RTX 3090 GPU.
		
	%------------------------------------------------------------------------
	\section{Additional Literature}
	
	An overview of the past challenges on mobile-related tasks together with the proposed solutions can be found in the following papers:
	
	\begin{itemize}
		\item Image Super-Resolution:\, \cite{ignatov2018pirm,cai2019ntire,timofte2018ntire,lugmayr2020ntire}
		\item Learned End-to-End ISP:\, \cite{ignatov2019aim,ignatov2020aim,wirzberger2022lan,ignatov2022microisp,ignatov2022pynetv2}
		\item RGB Image Enhancement:\, \cite{ignatov2018pirm,ignatov2019ntire,ignatov2017dslr,ignatov2018wespe}
		\item Bokeh Effect Rendering:\, \cite{ignatov2019aimBokeh,ignatov2020aimBokeh,ignatov2020rendering}
		\item Image Denoising:\, \cite{abdelhamed2019ntire,abdelhamed2020ntire,flepp2024real}
	\end{itemize}
	
	%-------------------------------------------------------------------------
	\section*{Acknowledgements}
	
	We thank AI Witchlabs, ETH Z\"urich, and the University of W\"urzburg (Computer Vision Lab), the organizers and sponsors of this Mobile AI 2026 challenge.
	
	\appendix
	\section{Teams and Affiliations}
	\label{sec:apd:team}
	
	\bigskip
	
	\subsection*{Mobile AI 2026 Team}
	\noindent\textit{\textbf{Title: }}\\ Mobile AI 2026 Bokeh Effect Rendering Challenge\\
	\noindent\textit{\textbf{Members:}}\\ Andrey Ignatov$^{1,3}$ \textit{(andrey@vision.ee.ethz.ch)}, Georgy Perevozchikov$^2$ \textit{(georgii.perevozchikov@uni-wuerzburg. de)}, Radu Timofte$^{2,3}$ \textit{(radu.timofte@uni-wuerzburg.de)}\\
	\noindent\textit{\textbf{Affiliations: }}\\
	$^1$ Computer Vision Lab, ETH Zurich, Switzerland\\
	$^2$ Computer Vision Lab, University of W\"urzburg, Germany\\
	$^3$ AI Witchlabs, Switzerland\\
	
	\subsection*{ZX VIP}
	\noindent\textit{\textbf{Title:}}\\ LiteBokeh: Compact Model for Real-time Bokeh Rendering~\cite{biao2026LiteBokeh} \\
	\noindent\textit{\textbf{Members: }}\\ Biao Wu \textit{(wu.biao@zte.com.cn)}, Yaowei Guo, Si Gao, Shaoli Liu, Chengjian Zheng, Diankai Zhang, Ning Wang\\
	\noindent\textit{\textbf{Affiliations: }}\\
	Central R\&D Institute, ZTE Corporation\\
	
	\subsection*{Motong AI Studio}
	\noindent\textit{\textbf{Title:}}\\ MT Bokeh Network \\
	\noindent\textit{\textbf{Members: }}\\ Kang Chen \textit{(chinatownwhite@jxnu.edu.cn)}, Shijun Yan, Aiwen Jiang, Zhifeng Wang, Qiuhai Yan, Sunzhe Yang\\
	\noindent\textit{\textbf{Affiliations: }}\\
	Jiangxi Normal University, China\\
	
	\subsection*{AVC2}
	\noindent\textit{\textbf{Members: }}\\ Hailong Yan \textit{(yanhailong@std.uestc.edu.cn)}, Ao Li, Xiangtao Zhang, Zhe Liu, Yijie Tang,
	Ce Zhu, Le Zhang\\
	\noindent\textit{\textbf{Affiliations: }}\\
	School of Information and Communication Engineering, University of Electronic Science and Technology of China (UESTC)\\
		
	\subsection*{Manis}
	\noindent\textit{\textbf{Members: }}\\ Dingyu Lai \textit{(markauto75@gmail.com)}, Zhi Xing Cai, Jia Hua Chen, Shaobo Zhang\\
	\noindent\textit{\textbf{Affiliations: }}\\
	Meitu Technology Co., Ltd.\\
	
	\subsection*{UCAS\_ICT}
	\noindent\textit{\textbf{Members: }}\\ Ligong Zhang \textit{(zhangligong24@mails.ucas.ac.cn)}, Chengzhi Sun, Xiaohai Xu, Ke Ma, Qianqian Xu, Qingming Huang\\
	\noindent\textit{\textbf{Affiliations: }}\\
	University of Chinese Academy of Sciences\\
	
	{\small
		\bibliographystyle{ieeenat_fullname}
		\bibliography{egbib}

@inproceedings{ignatov2021fastDepth,
  title={Fast and Accurate Single-Image Depth Estimation on Mobile Devices, Mobile AI 2021 Challenge: Report},
  author={Ignatov, Andrey and Malivenko, Grigory and Plowman, David and Shukla, Samarth and Timofte, Radu},
  booktitle={Proceedings of the IEEE/CVF Conference on Computer Vision and Pattern Recognition Workshops},
  pages={0--0},
  year={2021}
}

@inproceedings{ignatov2021real,
  title={Real-Time Quantized Image Super-Resolution on Mobile NPUs, Mobile AI 2021 Challenge: Report},
  author={Ignatov, Andrey and Timofte, Radu and Denna, Maurizio and Younes, Abdel},
  booktitle={Proceedings of the IEEE/CVF Conference on Computer Vision and Pattern Recognition Workshops},
  pages={0--0},
  year={2021}
}

@inproceedings{romero2021real,
  title={Real-Time Video Super-Resolution on Smartphones with Deep Learning, Mobile AI 2021 Challenge: Report},
  author={Ignatov, Andrey and Romero, Andres and Kim, Heewon and Timofte, Radu},
  booktitle={Proceedings of the IEEE/CVF Conference on Computer Vision and Pattern Recognition Workshops},
  pages={0--0},
  year={2021}
}

@inproceedings{ignatov2021learned,
  title={Learned Smartphone ISP on Mobile NPUs with Deep Learning, Mobile AI 2021 Challenge: Report},
  author={Ignatov, Andrey and Chiang, Jimmy and Kuo, Hsien-Kai and Sycheva, Anastasia and Timofte, Radu},
  booktitle={Proceedings of the IEEE/CVF Conference on Computer Vision and Pattern Recognition Workshops},
  pages={0--0},
  year={2021}
}

@inproceedings{ignatov2021fastDenoising,
  title={Fast Camera Image Denoising on Mobile GPUs with Deep Learning, Mobile AI 2021 Challenge: Report},
  author={Ignatov, Andrey and Byeoung-su, Kim and Timofte, Radu},
  booktitle={Proceedings of the IEEE/CVF Conference on Computer Vision and Pattern Recognition Workshops},
  pages={0--0},
  year={2021}
}

@inproceedings{ignatov2021fastSceneDetection,
  title={Fast and Accurate Quantized Camera Scene Detection on Smartphones, Mobile AI 2021 Challenge: Report},
  author={Ignatov, Andrey and Malivenko, Grigory and Timofte, Radu},
  booktitle={Proceedings of the IEEE/CVF Conference on Computer Vision and Pattern Recognition Workshops},
  pages={0--0},
  year={2021}
}

@inproceedings{ignatov2017dslr,
  title={Dslr-quality photos on mobile devices with deep convolutional networks},
  author={Ignatov, Andrey and Kobyshev, Nikolay and Timofte, Radu and Vanhoey, Kenneth and Van Gool, Luc},
  booktitle={Proceedings of the IEEE International Conference on Computer Vision},
  pages={3277--3285},
  year={2017}
}

@inproceedings{ignatov2018wespe,
  title={Wespe: weakly supervised photo enhancer for digital cameras},
  author={Ignatov, Andrey and Kobyshev, Nikolay and Timofte, Radu and Vanhoey, Kenneth and Van Gool, Luc},
  booktitle={Proceedings of the IEEE Conference on Computer Vision and Pattern Recognition Workshops},
  pages={691--700},
  year={2018}
}

@article{ignatov2020aim,
  title={AIM 2020 challenge on learned image signal processing pipeline},
  author={Ignatov, Andrey and Timofte, Radu and Zhang, Zhilu and Liu, Ming and Wang, Haolin and Zuo, Wangmeng and Zhang, Jiawei and Zhang, Ruimao and Peng, Zhanglin and Ren, Sijie and others},
  journal={arXiv preprint arXiv:2011.04994},
  year={2020}
}

@inproceedings{ignatov2020aimBokeh,
  title={AIM 2020 challenge on rendering realistic bokeh},
  author={Ignatov, Andrey and Timofte, Radu and Qian, Ming and Qiao, Congyu and Lin, Jiamin and Guo, Zhenyu and Li, Chenghua and Leng, Cong and Cheng, Jian and Peng, Juewen and others},
  booktitle={European Conference on Computer Vision},
  pages={213--228},
  year={2020},
  organization={Springer}
}

@inproceedings{ignatov2019ntire,
  title={Ntire 2019 challenge on image enhancement: Methods and results},
  author={Ignatov, Andrey and Timofte, Radu},
  booktitle={Proceedings of the IEEE/CVF Conference on Computer Vision and Pattern Recognition Workshops},
  pages={0--0},
  year={2019}
}

@inproceedings{ignatov2019aim,
  title={Aim 2019 challenge on raw to rgb mapping: Methods and results},
  author={Ignatov, Andrey and Timofte, Radu and Ko, Sung-Jea and Kim, Seung-Wook and Uhm, Kwang-Hyun and Ji, Seo-Won and Cho, Sung-Jin and Hong, Jun-Pyo and Mei, Kangfu and Li, Juncheng and others},
  booktitle={2019 IEEE/CVF International Conference on Computer Vision Workshop (ICCVW)},
  pages={3584--3590},
  year={2019},
  organization={IEEE}
}

@inproceedings{ignatov2019aimBokeh,
  title={Aim 2019 challenge on bokeh effect synthesis: Methods and results},
  author={Ignatov, Andrey and Patel, Jagruti and Timofte, Radu and Zheng, Bolun and Ye, Xin and Huang, Li and Tian, Xiang and Dutta, Saikat and Purohit, Kuldeep and Kandula, Praveen and others},
  booktitle={2019 IEEE/CVF International Conference on Computer Vision Workshop (ICCVW)},
  pages={3591--3598},
  year={2019},
  organization={IEEE}
}

@inproceedings{ignatov2018ai,
  title={Ai benchmark: Running deep neural networks on android smartphones},
  author={Ignatov, Andrey and Timofte, Radu and Chou, William and Wang, Ke and Wu, Max and Hartley, Tim and Van Gool, Luc},
  booktitle={Proceedings of the European Conference on Computer Vision (ECCV) Workshops},
  pages={0--0},
  year={2018}
}

@inproceedings{ignatov2019ai,
  title={Ai benchmark: All about deep learning on smartphones in 2019},
  author={Ignatov, Andrey and Timofte, Radu and Kulik, Andrei and Yang, Seungsoo and Wang, Ke and Baum, Felix and Wu, Max and Xu, Lirong and Van Gool, Luc},
  booktitle={2019 IEEE/CVF International Conference on Computer Vision Workshop (ICCVW)},
  pages={3617--3635},
  year={2019},
  organization={IEEE}
}

@inproceedings{chiang2020deploying,
  title={Deploying image deblurring across mobile devices: A perspective of quality and latency},
  author={Chiang, Cheng-Ming and Tseng, Yu and Xu, Yu-Syuan and Kuo, Hsien-Kai and Tsai, Yi-Min and Chen, Guan-Yu and Tan, Koan-Sin and Wang, Wei-Ting and Lin, Yu-Chieh and Tseng, Shou-Yao Roy and others},
  booktitle={Proceedings of the IEEE/CVF Conference on Computer Vision and Pattern Recognition Workshops},
  pages={502--503},
  year={2020}
}

@article{ignatov2020controlling,
  title={Controlling information capacity of binary neural network},
  author={Ignatov, Dmitry and Ignatov, Andrey},
  journal={Pattern Recognition Letters},
  volume={138},
  pages={276--281},
  year={2020},
  publisher={Elsevier}
}

@inproceedings{howard2019searching,
  title={Searching for mobilenetv3},
  author={Howard, Andrew and Sandler, Mark and Chu, Grace and Chen, Liang-Chieh and Chen, Bo and Tan, Mingxing and Wang, Weijun and Zhu, Yukun and Pang, Ruoming and Vasudevan, Vijay and others},
  booktitle={Proceedings of the IEEE/CVF International Conference on Computer Vision},
  pages={1314--1324},
  year={2019}
}

@inproceedings{tan2019mnasnet,
  title={Mnasnet: Platform-aware neural architecture search for mobile},
  author={Tan, Mingxing and Chen, Bo and Pang, Ruoming and Vasudevan, Vijay and Sandler, Mark and Howard, Andrew and Le, Quoc V},
  booktitle={Proceedings of the IEEE/CVF Conference on Computer Vision and Pattern Recognition},
  pages={2820--2828},
  year={2019}
}

@inproceedings{wu2019fbnet,
  title={Fbnet: Hardware-aware efficient convnet design via differentiable neural architecture search},
  author={Wu, Bichen and Dai, Xiaoliang and Zhang, Peizhao and Wang, Yanghan and Sun, Fei and Wu, Yiming and Tian, Yuandong and Vajda, Peter and Jia, Yangqing and Keutzer, Kurt},
  booktitle={Proceedings of the IEEE/CVF Conference on Computer Vision and Pattern Recognition},
  pages={10734--10742},
  year={2019}
}

@inproceedings{wan2020fbnetv2,
  title={Fbnetv2: Differentiable neural architecture search for spatial and channel dimensions},
  author={Wan, Alvin and Dai, Xiaoliang and Zhang, Peizhao and He, Zijian and Tian, Yuandong and Xie, Saining and Wu, Bichen and Yu, Matthew and Xu, Tao and Chen, Kan and others},
  booktitle={Proceedings of the IEEE/CVF Conference on Computer Vision and Pattern Recognition},
  pages={12965--12974},
  year={2020}
}

@inproceedings{cai2020zeroq,
  title={Zeroq: A novel zero shot quantization framework},
  author={Cai, Yaohui and Yao, Zhewei and Dong, Zhen and Gholami, Amir and Mahoney, Michael W and Keutzer, Kurt},
  booktitle={Proceedings of the IEEE/CVF Conference on Computer Vision and Pattern Recognition},
  pages={13169--13178},
  year={2020}
}

@article{uhlich2019mixed,
  title={Mixed precision dnns: All you need is a good parametrization},
  author={Uhlich, Stefan and Mauch, Lukas and Cardinaux, Fabien and Yoshiyama, Kazuki and Garcia, Javier Alonso and Tiedemann, Stephen and Kemp, Thomas and Nakamura, Akira},
  journal={arXiv preprint arXiv:1905.11452},
  year={2019}
}

@article{jain2019trained,
  title={Trained quantization thresholds for accurate and efficient fixed-point inference of deep neural networks},
  author={Jain, Sambhav R and Gural, Albert and Wu, Michael and Dick, Chris H},
  journal={arXiv preprint arXiv:1903.08066},
  year={2019}
}

@inproceedings{jacob2018quantization,
  title={Quantization and training of neural networks for efficient integer-arithmetic-only inference},
  author={Jacob, Benoit and Kligys, Skirmantas and Chen, Bo and Zhu, Menglong and Tang, Matthew and Howard, Andrew and Adam, Hartwig and Kalenichenko, Dmitry},
  booktitle={Proceedings of the IEEE Conference on Computer Vision and Pattern Recognition},
  pages={2704--2713},
  year={2018}
}

@inproceedings{liu2018bi,
  title={Bi-real net: Enhancing the performance of 1-bit cnns with improved representational capability and advanced training algorithm},
  author={Liu, Zechun and Wu, Baoyuan and Luo, Wenhan and Yang, Xin and Liu, Wei and Cheng, Kwang-Ting},
  booktitle={Proceedings of the European conference on computer vision (ECCV)},
  pages={722--737},
  year={2018}
}

@inproceedings{li2019learning,
  title={Learning filter basis for convolutional neural network compression},
  author={Li, Yawei and Gu, Shuhang and Gool, Luc Van and Timofte, Radu},
  booktitle={Proceedings of the IEEE/CVF International Conference on Computer Vision},
  pages={5623--5632},
  year={2019}
}

@inproceedings{ignatov2020rendering,
  title={Rendering natural camera bokeh effect with deep learning},
  author={Ignatov, Andrey and Patel, Jagruti and Timofte, Radu},
  booktitle={Proceedings of the IEEE/CVF Conference on Computer Vision and Pattern Recognition Workshops},
  pages={418--419},
  year={2020}
}

@inproceedings{liu2019metapruning,
  title={Metapruning: Meta learning for automatic neural network channel pruning},
  author={Liu, Zechun and Mu, Haoyuan and Zhang, Xiangyu and Guo, Zichao and Yang, Xin and Cheng, Kwang-Ting and Sun, Jian},
  booktitle={Proceedings of the IEEE/CVF International Conference on Computer Vision},
  pages={3296--3305},
  year={2019}
}

@inproceedings{obukhov2020t,
  title={T-basis: a compact representation for neural networks},
  author={Obukhov, Anton and Rakhuba, Maxim and Georgoulis, Stamatios and Kanakis, Menelaos and Dai, Dengxin and Van Gool, Luc},
  booktitle={International Conference on Machine Learning},
  pages={7392--7404},
  year={2020},
  organization={PMLR}
}

@inproceedings{yang2019quantization,
  title={Quantization networks},
  author={Yang, Jiwei and Shen, Xu and Xing, Jun and Tian, Xinmei and Li, Houqiang and Deng, Bing and Huang, Jianqiang and Hua, Xian-sheng},
  booktitle={Proceedings of the IEEE/CVF Conference on Computer Vision and Pattern Recognition},
  pages={7308--7316},
  year={2019}
}

@inproceedings{abdelhamed2020ntire,
  title={Ntire 2020 challenge on real image denoising: Dataset, methods and results},
  author={Abdelhamed, Abdelrahman and Afifi, Mahmoud and Timofte, Radu and Brown, Michael S},
  booktitle={Proceedings of the IEEE/CVF Conference on Computer Vision and Pattern Recognition Workshops},
  pages={496--497},
  year={2020}
}

@inproceedings{abdelhamed2019ntire,
  title={Ntire 2019 challenge on real image denoising: Methods and results},
  author={Abdelhamed, Abdelrahman and Timofte, Radu and Brown, Michael S},
  booktitle={Proceedings of the IEEE/CVF Conference on Computer Vision and Pattern Recognition Workshops},
  pages={0--0},
  year={2019}
}

@inproceedings{timofte2018ntire,
  title={Ntire 2018 challenge on single image super-resolution: Methods and results},
  author={Timofte, Radu and Gu, Shuhang and Wu, Jiqing and Van Gool, Luc},
  booktitle={Proceedings of the IEEE conference on computer vision and pattern recognition workshops},
  pages={852--863},
  year={2018}
}

@inproceedings{lugmayr2020ntire,
  title={Ntire 2020 challenge on real-world image super-resolution: Methods and results},
  author={Lugmayr, Andreas and Danelljan, Martin and Timofte, Radu},
  booktitle={Proceedings of the IEEE/CVF Conference on Computer Vision and Pattern Recognition Workshops},
  pages={494--495},
  year={2020}
}

@inproceedings{cai2019ntire,
  title={Ntire 2019 challenge on real image super-resolution: Methods and results},
  author={Cai, Jianrui and Gu, Shuhang and Timofte, Radu and Zhang, Lei},
  booktitle={Proceedings of the IEEE/CVF Conference on Computer Vision and Pattern Recognition Workshops},
  pages={0--0},
  year={2019}
}

@inproceedings{ignatov2018pirm,
  title={Pirm challenge on perceptual image enhancement on smartphones: Report},
  author={Ignatov, Andrey and Timofte, Radu and Van Vu, Thang and Minh Luu, Tung and X Pham, Trung and Van Nguyen, Cao and Kim, Yongwoo and Choi, Jae-Seok and Kim, Munchurl and Huang, Jie and others},
  booktitle={Proceedings of the European Conference on Computer Vision (ECCV) Workshops},
  pages={0--0},
  year={2018}
}

@inproceedings{ignatov2022pynetv2,
  title={PyNet-V2 Mobile: Efficient On-Device Photo Processing With Neural Networks},
  author={Ignatov, Andrey and Malivenko, Grigory and Timofte, Radu and Tseng, Yu and Xu, Yu-Syuan and Yu, Po-Hsiang and Chiang, Cheng-Ming and Kuo, Hsien-Kai and Chen, Min-Hung and Cheng, Chia-Ming and Van Gool, Luc},
  booktitle={2021 26th International Conference on Pattern Recognition (ICPR)},
  year={2022},
  organization={IEEE}
}

@inproceedings{ignatov2022microisp,
  title={MicroISP: Processing 32MP Photos on Mobile Devices with Deep Learning},
  author={Ignatov, Andrey and Sycheva, Anastasia and Timofte, Radu and Tseng, Yu and Xu, Yu-Syuan and Yu, Po-Hsiang and Chiang, Cheng-Ming and Kuo, Hsien-Kai and Chen, Min-Hung  and Cheng, Chia-Ming  and Van Gool, Luc},
  booktitle={European Conference on Computer Vision},
  year={2022}
}

@article{zhuo2022empirical,
  title={An empirical study of low precision quantization for TinyML},
  author={Zhuo, Shaojie and Chen, Hongyu and Ramakrishnan, Ramchalam Kinattinkara and Chen, Tommy and Feng, Chen and Lin, Yicheng and Zhang, Parker and Shen, Liang},
  journal={arXiv preprint arXiv:2203.05492},
  year={2022}
}

@inproceedings{bhalgat2020lsq+,
  title={Lsq+: Improving low-bit quantization through learnable offsets and better initialization},
  author={Bhalgat, Yash and Lee, Jinwon and Nagel, Markus and Blankevoort, Tijmen and Kwak, Nojun},
  booktitle={Proceedings of the IEEE/CVF conference on computer vision and pattern recognition workshops},
  pages={696--697},
  year={2020}
}

@article{nagel2021white,
  title={A white paper on neural network quantization},
  author={Nagel, Markus and Fournarakis, Marios and Amjad, Rana Ali and Bondarenko, Yelysei and Van Baalen, Mart and Blankevoort, Tijmen},
  journal={arXiv preprint arXiv:2106.08295},
  year={2021}
}

@article{tan2024mobilequant,
  title={Mobilequant: Mobile-friendly quantization for on-device language models},
  author={Tan, Fuwen and Lee, Royson and Hu, Shell Xu and Bhattacharya, Sourav and Hospedales, Timothy and Tzimiropoulos, Georgios and Martinez, Brais and others},
  journal={arXiv preprint arXiv:2408.13933},
  year={2024}
}

@article{siddegowda2022neural,
  title={Neural network quantization with ai model efficiency toolkit (aimet)},
  author={Siddegowda, Sangeetha and Fournarakis, Marios and Nagel, Markus and Blankevoort, Tijmen and Patel, Chirag and Khobare, Abhijit},
  journal={arXiv preprint arXiv:2201.08442},
  year={2022}
}

@article{lin2025awq,
  title={AWQ: Activation-aware Weight Quantization for On-Device LLM Compression and Acceleration},
  author={Lin, Ji and Tang, Jiaming and Tang, Haotian and Yang, Shang and Xiao, Guangxuan and Han, Song},
  journal={GetMobile: Mobile Computing and Communications},
  volume={28},
  number={4},
  pages={12--17},
  year={2025},
  publisher={ACM New York, NY, USA}
}

@article{bondarenko2024low,
  title={Low-rank quantization-aware training for llms},
  author={Bondarenko, Yelysei and Del Chiaro, Riccardo and Nagel, Markus},
  journal={arXiv preprint arXiv:2406.06385},
  year={2024}
}

@article{bondarenko2021understanding,
  title={Understanding and overcoming the challenges of efficient transformer quantization},
  author={Bondarenko, Yelysei and Nagel, Markus and Blankevoort, Tijmen},
  journal={arXiv preprint arXiv:2109.12948},
  year={2021}
}

@article{li2021mqbench,
  title={MQBench: Towards reproducible and deployable model quantization benchmark},
  author={Li, Yuhang and Shen, Mingzhu and Ma, Jian and Ren, Yan and Zhao, Mingxin and Zhang, Qi and Gong, Ruihao and Yu, Fengwei and Yan, Junjie},
  journal={arXiv preprint arXiv:2111.03759},
  year={2021}
}

@inproceedings{wang2024towards,
  title={Towards Efficient Inference on Mobile Device via Pruning},
  author={Wang, Zhiyuan and Tan, Haisheng},
  booktitle={2024 10th International Conference on Big Data Computing and Communications (BigCom)},
  pages={26--33},
  year={2024},
  organization={IEEE}
}

@article{kim2021pqk,
  title={PQK: model compression via pruning, quantization, and knowledge distillation},
  author={Kim, Jangho and Chang, Simyung and Kwak, Nojun},
  journal={arXiv preprint arXiv:2106.14681},
  year={2021}
}

@article{zheng2022model,
  title={Model compression based on differentiable network channel pruning},
  author={Zheng, Yu-Jie and Chen, Si-Bao and Ding, Chris HQ and Luo, Bin},
  journal={IEEE Transactions on Neural Networks and Learning Systems},
  volume={34},
  number={12},
  pages={10203--10212},
  year={2022},
  publisher={IEEE}
}

@article{kuzmin2023pruning,
  title={Pruning vs quantization: Which is better?},
  author={Kuzmin, Andrey and Nagel, Markus and Van Baalen, Mart and Behboodi, Arash and Blankevoort, Tijmen},
  journal={Advances in neural information processing systems},
  volume={36},
  pages={62414--62427},
  year={2023}
}

@article{xu2023sparsebytenn,
  title={SparseByteNN: A Novel Mobile Inference Acceleration Framework Based on Fine-Grained Group Sparsity},
  author={Xu, Haitao and Liu, Songwei and Xu, Yuyang and Wang, Shuai and Li, Jiashi and Yan, Chenqian and Li, Liangqiang and Fu, Lean and Pan, Xin and Chen, Fangmin},
  journal={arXiv preprint arXiv:2310.19509},
  year={2023}
}

@article{hawks2021ps,
  title={Ps and qs: Quantization-aware pruning for efficient low latency neural network inference},
  author={Hawks, Benjamin and Duarte, Javier and Fraser, Nicholas J and Pappalardo, Alessandro and Tran, Nhan and Umuroglu, Yaman},
  journal={Frontiers in Artificial Intelligence},
  volume={4},
  pages={676564},
  year={2021},
  publisher={Frontiers Media SA}
}

@inproceedings{wu2022compiler,
  title={Compiler-aware neural architecture search for on-mobile real-time super-resolution},
  author={Wu, Yushu and Gong, Yifan and Zhao, Pu and Li, Yanyu and Zhan, Zheng and Niu, Wei and Tang, Hao and Qin, Minghai and Ren, Bin and Wang, Yanzhi},
  booktitle={European Conference on Computer Vision},
  pages={92--111},
  year={2022},
  organization={Springer}
}

@article{chitty2022neural,
  title={Neural architecture search survey: A hardware perspective},
  author={Chitty-Venkata, Krishna Teja and Somani, Arun K},
  journal={ACM Computing Surveys},
  volume={55},
  number={4},
  pages={1--36},
  year={2022},
  publisher={ACM New York, NY}
}

@inproceedings{mills2021profiling,
  title={Profiling neural blocks and design spaces for mobile neural architecture search},
  author={Mills, Keith G and Han, Fred X and Zhang, Jialin and Changiz Rezaei, Seyed Saeed and Chudak, Fabian and Lu, Wei and Lian, Shuo and Jui, Shangling and Niu, Di},
  booktitle={Proceedings of the 30th ACM International Conference on Information \& Knowledge Management},
  pages={4026--4035},
  year={2021}
}

@inproceedings{chu2021discovering,
  title={Discovering multi-hardware mobile models via architecture search},
  author={Chu, Grace and Arikan, Okan and Bender, Gabriel and Wang, Weijun and Brighton, Achille and Kindermans, Pieter-Jan and Liu, Hanxiao and Akin, Berkin and Gupta, Suyog and Howard, Andrew},
  booktitle={Proceedings of the IEEE/CVF Conference on Computer Vision and Pattern Recognition},
  pages={3022--3031},
  year={2021}
}

@inproceedings{yoshihama2023hardware,
  title={Hardware-Aware Zero-Shot Neural Architecture Search},
  author={Yoshihama, Yutaka and Yadani, Kenichi and Isobe, Shota},
  booktitle={2023 18th International Conference on Machine Vision and Applications (MVA)},
  pages={1--5},
  year={2023},
  organization={IEEE}
}

@inproceedings{zhan2021achieving,
  title={Achieving on-mobile real-time super-resolution with neural architecture and pruning search},
  author={Zhan, Zheng and Gong, Yifan and Zhao, Pu and Yuan, Geng and Niu, Wei and Wu, Yushu and Zhang, Tianyun and Jayaweera, Malith and Kaeli, David and Ren, Bin and others},
  booktitle={Proceedings of the IEEE/CVF international conference on computer vision},
  pages={4821--4831},
  year={2021}
}

@Misc{LiteRT2025,
  author = {LiteRT overview},
  title  = {\url{https://ai.google.dev/edge/litert}},
  year={2025}
}

@inproceedings{ignatov2025MAISR,
  title={Quantized Image Super-Resolution on Mobile NPUs, Mobile AI 2025 Challenge: Report},
  author={Ignatov, Andrey and Perevozchikov, Georgy and Timofte, Radu},
  booktitle={Proceedings of the IEEE/CVF Conference on Computer Vision and Pattern Recognition Workshops},
  pages={0--0},
  year={2025}
}

@inproceedings{ignatov2025MAIRGB,
  title={RGB Photo Enhancement on Mobile GPUs, Mobile AI 2025 Challenge: Report},
  author={Ignatov, Andrey and Perevozchikov, Georgy and Timofte, Radu},
  booktitle={Proceedings of the IEEE/CVF Conference on Computer Vision and Pattern Recognition Workshops},
  pages={0--0},
  year={2025}
}

@inproceedings{ignatov2025MAIRAW,
  title={Learned Smartphone ISP on Mobile GPUs, Mobile AI 2025 Challenge: Report},
  author={Ignatov, Andrey and Perevozchikov, Georgy and Timofte, Radu},
  booktitle={Proceedings of the IEEE/CVF Conference on Computer Vision and Pattern Recognition Workshops},
  pages={0--0},
  year={2025}
}

@inproceedings{flepp2024real,
  title={Real-World Mobile Image Denoising Dataset with Efficient Baselines},
  author={Flepp, Roman and Ignatov, Andrey and Timofte, Radu and Van Gool, Luc},
  booktitle={Proceedings of the IEEE/CVF Conference on Computer Vision and Pattern Recognition},
  pages={22368--22377},
  year={2024}
}

@inproceedings{ignatov2022power,
  title={Power efficient video super-resolution on mobile npus with deep learning, mobile ai \& aim 2022 challenge: Report},
  author={Ignatov, Andrey and Timofte, Radu and Chiang, Cheng-Ming and Kuo, Hsien-Kai and Xu, Yu-Syuan and Lee, Man-Yu and Lu, Allen and Cheng, Chia-Ming and Chen, Chih-Cheng and Yong, Jia-Ying and others},
  booktitle={European Conference on Computer Vision},
  pages={130--152},
  year={2022},
  organization={Springer}
}

@inproceedings{ignatov2022realistic,
  title={Realistic bokeh effect rendering on mobile gpus, mobile ai \& aim 2022 challenge: report},
  author={Ignatov, Andrey and Timofte, Radu and Zhang, Jin and Zhang, Feng and Yu, Gaocheng and Ma, Zhe and Wang, Hongbin and Kwon, Minsu and Qian, Haotian and Tong, Wentao and others},
  booktitle={European Conference on Computer Vision},
  pages={153--173},
  year={2022},
  organization={Springer}
}

@inproceedings{ignatov2022learned,
  title={Learned smartphone ISP on mobile GPUs with deep learning, mobile AI \& AIM 2022 challenge: report},
  author={Ignatov, Andrey and Timofte, Radu and Liu, Shuai and Feng, Chaoyu and Bai, Furui and Wang, Xiaotao and Lei, Lei and Yi, Ziyao and Xiang, Yan and Liu, Zibin and others},
  booktitle={European Conference on Computer Vision},
  pages={44--70},
  year={2022},
  organization={Springer}
}

@inproceedings{ignatov2022efficient,
  title={Efficient single-image depth estimation on mobile devices, mobile AI \& AIM 2022 challenge: report},
  author={Ignatov, Andrey and Malivenko, Grigory and Timofte, Radu and Treszczotko, Lukasz and Chang, Xin and Ksiazek, Piotr and Lopuszynski, Michal and Pioro, Maciej and Rudnicki, Rafal and Smyl, Maciej and others},
  booktitle={European Conference on Computer Vision},
  pages={71--91},
  year={2022},
  organization={Springer}
}

@inproceedings{wirzberger2022lan,
  title={LAN: Lightweight attention-based network for raw-to-RGB smartphone image processing},
  author={Wirzberger Raimundo, Daniel and Ignatov, Andrey and Timofte, Radu},
  booktitle={2022 IEEE/CVF Conference on Computer Vision and Pattern Recognition Workshops (CVPRW)},
  pages={807--815},
  year={2022},
  organization={IEEE}
}

@inproceedings{pouget2021fast,
  title={Fast and accurate camera scene detection on smartphones},
  author={Pouget, Angeline and Ramesh, Sidharth and Giang, Maximilian and Chandrapalan, Ramithan and Tanner, Toni and Prussing, Moritz and Timofte, Radu and Ignatov, Andrey},
  booktitle={Proceedings of the IEEE/CVF Conference on Computer Vision and Pattern Recognition},
  pages={2569--2580},
  year={2021}
}

@article{banner2019post,
  title={Post training 4-bit quantization of convolutional networks for rapid-deployment},
  author={Banner, Ron and Nahshan, Yury and Soudry, Daniel},
  journal={Advances in neural information processing systems},
  volume={32},
  year={2019}
}

@article{kim2023memory,
  title={Memory-efficient fine-tuning of compressed large language models via sub-4-bit integer quantization},
  author={Kim, Jeonghoon and Lee, Jung Hyun and Kim, Sungdong and Park, Joonsuk and Yoo, Kang Min and Kwon, Se Jung and Lee, Dongsoo},
  journal={Advances in Neural Information Processing Systems},
  volume={36},
  pages={36187--36207},
  year={2023}
}

@inproceedings{dettmers2023case,
  title={The case for 4-bit precision: k-bit inference scaling laws},
  author={Dettmers, Tim and Zettlemoyer, Luke},
  booktitle={International Conference on Machine Learning},
  pages={7750--7774},
  year={2023},
  organization={PMLR}
}

@inproceedings{li2025memory,
  title={Memory-efficient 4-bit preconditioned stochastic optimization},
  author={Li, Jingyang and Ding, Kuangyu and Toh, Kim-Chuan and Zhou, Pan},
  booktitle={Proceedings of the IEEE/CVF International Conference on Computer Vision},
  pages={22633--22643},
  year={2025}
}

@article{lee2019device,
  title={On-device neural net inference with mobile gpus},
  author={Lee, Juhyun and Chirkov, Nikolay and Ignasheva, Ekaterina and Pisarchyk, Yury and Shieh, Mogan and Riccardi, Fabio and Sarokin, Raman and Kulik, Andrei and Grundmann, Matthias},
  journal={arXiv preprint arXiv:1907.01989},
  year={2019}
}

@inproceedings{shen2016automatic,
  title={Automatic portrait segmentation for image stylization},
  author={Shen, Xiaoyong and Hertzmann, Aaron and Jia, Jiaya and Paris, Sylvain and Price, Brian and Shechtman, Eli and Sachs, Ian},
  booktitle={Computer Graphics Forum},
  volume={35},
  number={2},
  pages={93--102},
  year={2016},
  organization={Wiley Online Library}
}

@inproceedings{shen2016deep,
  title={Deep automatic portrait matting},
  author={Shen, Xiaoyong and Tao, Xin and Gao, Hongyun and Zhou, Chao and Jia, Jiaya},
  booktitle={European conference on computer vision},
  pages={92--107},
  year={2016},
  organization={Springer}
}

@inproceedings{zhu2017fast,
  title={Fast deep matting for portrait animation on mobile phone},
  author={Zhu, Bingke and Chen, Yingying and Wang, Jinqiao and Liu, Si and Zhang, Bo and Tang, Ming},
  booktitle={Proceedings of the 25th ACM international conference on Multimedia},
  pages={297--305},
  year={2017}
}

@inproceedings{ha2016high,
  title={High-quality depth from uncalibrated small motion clip},
  author={Ha, Hyowon and Im, Sunghoon and Park, Jaesik and Jeon, Hae-Gon and Kweon, In So},
  booktitle={Proceedings of the IEEE conference on computer vision and pattern Recognition},
  pages={5413--5421},
  year={2016}
}

@inproceedings{yu20143d,
  title={3d reconstruction from accidental motion},
  author={Yu, Fisher and Gallup, David},
  booktitle={Proceedings of the IEEE Conference on Computer Vision and Pattern Recognition},
  pages={3986--3993},
  year={2014}
}

@Misc{Hernandez2014Lens,
  author = {Lens Blur in the new Google Camera app},
  title  = {https://ai.googleblog.com/2014/04/lens-blur-in-new-google-camera-app.html},
}

@inproceedings{barron2015fast,
  title={Fast bilateral-space stereo for synthetic defocus},
  author={Barron, Jonathan T and Adams, Andrew and Shih, YiChang and Hern{\'a}ndez, Carlos},
  booktitle={Proceedings of the IEEE Conference on Computer Vision and Pattern Recognition},
  pages={4466--4474},
  year={2015}
}

@inproceedings{fausto2022depth,
  title={PhoneDepth: A Dataset for Monocular Depth Estimation on Mobile Devices},
  author={Benavides, Fausto Tapia and Ignatov, Andrey and Timofte, Radu},
  booktitle={Proceedings of the IEEE/CVF conference on computer vision and pattern recognition},
  pages={0--0},
  year={2022}
}

@inproceedings{qian2020bggan,
  title={Bggan: Bokeh-glass generative adversarial network for rendering realistic bokeh},
  author={Qian, Ming and Qiao, Congyu and Lin, Jiamin and Guo, Zhenyu and Li, Chenghua and Leng, Cong and Cheng, Jian},
  booktitle={European Conference on Computer Vision},
  pages={229--244},
  year={2020},
  organization={Springer}
}
	}
	
\end{document}